%% file: paper_arxiv.tex
\documentclass[10pt,twocolumn]{article}

\usepackage[T1]{fontenc}
\usepackage[utf8]{inputenc}
\usepackage{mathptmx}
\usepackage[a4paper,margin=1.8cm,columnsep=0.6cm]{geometry}
\usepackage{amsmath,amssymb}
\usepackage{graphicx}
\usepackage[hidelinks]{hyperref}
\usepackage{natbib}
\usepackage{authblk}
\usepackage{caption}

\graphicspath{{figures/}}

\usepackage{booktabs,multirow,siunitx,float}
\input{terms}
\usepackage{xcolor}
\newif\ifreview \reviewfalse
\newcounter{revnote}

\input{tables/numbers}

\begin{document}

\twocolumn[
{\centering
\LARGE\bfseries Neural Tensor Tomography: implicit neural fields\\
for X-ray scattering of nanostructured materials\par
\vspace{0.8em}
\large\normalfont Luis Barba,\textsuperscript{1} Benjamin Béjar,\textsuperscript{1} Marianne Liebi\textsuperscript{2,3}\par
\vspace{0.4em}
\small \textsuperscript{1}Swiss Data Science Center (SDSC) at the Paul Scherrer Institute (PSI), Villigen, Switzerland\\
\textsuperscript{2}Center for Photon Science, Paul Scherrer Institute (PSI), Villigen, Switzerland\\
\textsuperscript{3}Institute of Materials, \'Ecole Polytechnique F\'ed\'erale de Lausanne (EPFL), Lausanne, Switzerland\\
E-mail: luis.barba-flores@psi.ch, benjamin.bejar@psi.ch, marianne.liebi@psi.ch\par
}
\vspace{1.2em}

\noindent\textbf{Abstract:}
Small- and wide-angle X-ray scattering tensor tomography recovers non-destructively the orientation of nanostructure inside macroscopic samples, such as collagen fibrils in bone. Three barriers limit their routine use. First, the goniometer cannot reach all sample orientations, which leaves a missing wedge that no measurement constrains. Second, dense angular sampling is costly and time-consuming, so the number of projections, and hence the reconstruction quality, is traded against beamtime. Third, existing algorithms do not perform well across samples, and the lack of a ground truth limits an objective comparison. In this paper, we use computer-vision machinery to address these barriers by recasting the reconstruction as the training of an implicit neural field. Neighboring voxels share the parameters of a network, so directions constrained at one voxel inform the unmeasured directions of its neighbors, which mitigates the missing wedge and lets fewer projections suffice. One configuration, with no symmetry assumption, replaces the choice among algorithms. The resulting method, NeTT, matches or improves on all baselines from \texttt{mumott} on three phantoms with ground truth and four experimental datasets, lowers the orientation error on every phantom, also against baselines with tuned regularization, and reaches the best baseline's accuracy with a fraction of the projections.

\vspace{0.8em}

\vspace{1.2em}
\hrule
\vspace{1.2em}
]

\section{Introduction}

Small-angle X-ray scattering (SAXS) reports on the size, shape and orientation of nanoscale structure averaged over the illuminated volume; X-ray diffraction, also called wide-angle X-ray scattering (WAXS), does the same for the crystal structure and the orientation of crystallites. Focusing the beam and raster scanning the sample turns this into an imaging method, and combining the scan with tomographic rotation extends it to three dimensions \citep{Liebi2015,Schaff2015}. The two variants, SAXS and WAXS tensor tomography, are referred to together as \SWASTT. What makes the tensor variant distinctive is that the quantity reconstructed in each voxel is not a number but a function: the reciprocal-space map (RSM), which describes how strongly that voxel scatters as a function of direction. This angular structure carries the orientation information (the direction of mineralized collagen in bone, of fibers in a composite, of crystallites in a metal), and it is why \SWASTT has attracted interest across materials science and biology. The reason is that many properties of natural and engineered materials, such as stiffness, strength or transport, are set by the orientation of structures much smaller than the sample. While electron microscopy can directly image these structures, the low penetration of the electron beam limits its use to surfaces or very thin sections; \SWASTT maps their orientation non-destructively throughout a macroscopic sample, but probes them only indirectly, through the scattering \citep{Georgiadis2016}. 

However, the method is still restricted to expert users, which keeps it out of reach of many materials scientists who have access to the beamlines but not to the specialized reconstruction expertise, even though it is available at the beamlines of several synchrotrons \citep{Grunewald2020,Conceicao2024,Nygard2024,Appel2025,Rabnawaz2026} and the reconstruction code is available as open-source software \citep{mumott}. We identify three barriers: the goniometer cannot reach all sample orientations, which leaves a missing wedge that no measurement constrains; the measurements are long and the sampling choices are empirical, because dense angular sampling takes more beamtime than is available; and the reconstruction procedures, which have seen significant development in the past ten years, require a choice among several algorithms and a fine tuning of parameters that are hard to assess without prior knowledge, while their result, a three-dimensional reciprocal space in each voxel and hence a six-dimensional dataset, is hard to inspect and may suffer from reconstruction artifacts. 

We address them with a method that shares parameters between voxels, which mitigates the missing wedge and, on the phantoms, reaches the accuracy of the best baseline with \spFactorT\ to \spFactorW\ times fewer projections, and that does so with a single configuration, which replaces the choice among algorithms.

\begin{figure*}[t]
\centering
\includegraphics[width=0.95\textwidth]{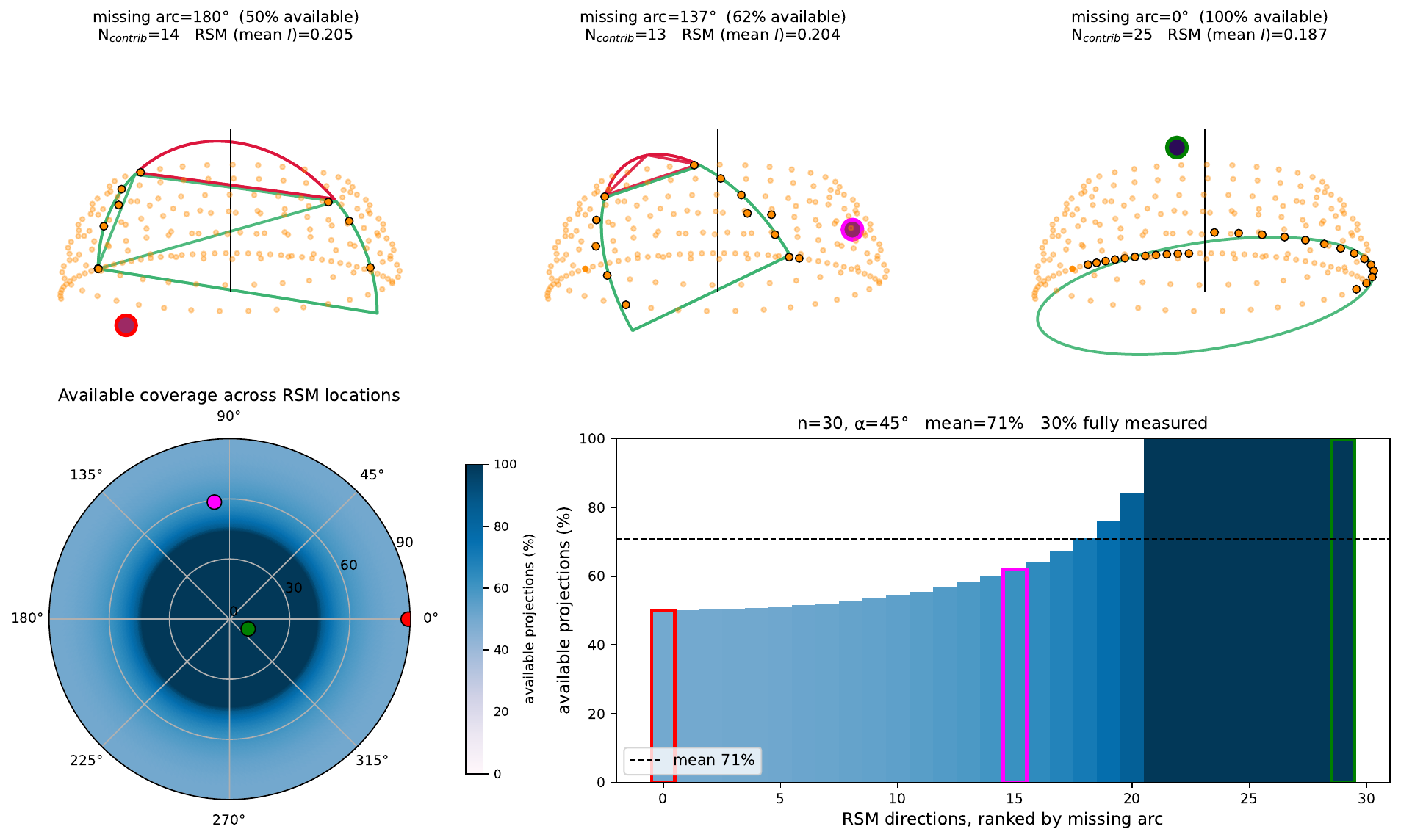}
\caption{Why coverage depends on the RSM-location, shown on the measured geometry of the trabecular bone. Top: three RSM-locations, from the worst to the best covered. Each panel shows the upper half of the unit sphere (tilt axis vertical), the \num{224} measured beam directions (faint dots; those close enough to constrain the RSM-location are outlined) and the great circle orthogonal to the RSM-location, in green where the \SI{45}{\degree} tilt limit lets the goniometer reach it and in red where it does not; a full green ring means that the RSM-location is fully measured. Bottom left: coverage over the whole hemisphere of the RSM shell, which depends only on the angle to the tilt axis and is therefore ring-shaped. Bottom right: coverage of the $30$ RSM-locations used throughout, ranked from worst to best.} 
\label{fig:wedge-explainer}
\end{figure*}

The price for the reciprocal-space map of every voxel is data. A projection is itself a two-dimensional raster scan, and projections must be recorded around two rotation axes, with the third rotation supplied by the azimuthal angle of the detector. Sampling densely enough to satisfy the Crowther criterion \citep{Crowther1970} on both axes is out of reach at any synchrotron, so measurements follow empirical sampling rules and take tens of hours, a time that is being reduced by experimental progress \citep{Appel2025}. A more fundamental limitation is reach: the sample is tilted by a goniometer, and beyond roughly \SI{45}{\degree} the mount itself gets in the way, so a whole cone of sample orientations is inaccessible in a single mounting. In scalar tomography, such a missing range of angles is a classical subject: with filtered backprojection it produces streaks along lines tangent to the edges of the object whose orientations lie at the ends of the measured range, and algorithms differ in how many of these artifacts they add \citep{Frikel2013}. 
In \SWASTT the same problem appears in every RSM-location at once. Each location of the RSM defines a scalar volume, the intensity scattered along that location, and this volume is reconstructed from the projections as a tomography problem of its own \citep{Schaff2015}, but it is probed only over an arc of sample orientations; \citet{Nielsen2024} showed that for some locations part of that arc is empty, yielding a reconstruction problem with a \emph{missing wedge} that is different for every RSM-location and affects the angular as well as the spatial reconstruction (Fig.~\ref{fig:wedge-explainer}). The figure makes this concrete on the measured geometry of the trabecular bone used below: for three RSM-locations it shows which of the \num{224} measured projections actually constrain it.
Moreover, it also depicts how the coverage of different RSM-locations admits missing wedges spanning from \SI{0}{\percent} to \SI{50}{\percent} of the arc that constrains them. Roughly a third of the RSM-locations are fully measured and the rest carry some missing wedge. 

\citet{Nielsen2024} also remounted a sample of trabecular bone in a second orientation and merged the two acquisitions, which produced an experimental dataset with complete angular coverage against which limited-coverage reconstructions can be judged. Means and relative anisotropies survive the missing wedge reasonably well, and so does the orientation for voxels with one main orientation, while sharper angular features and more complex orientations degrade.

That leaves an obvious question. The missing wedge is a property of the acquisition, and short of remounting every sample, which doubles an already expensive measurement and risks damaging or losing the sample, it cannot be removed experimentally. Can it be compensated for during reconstruction?

Conventional reconstructions describe the RSM of each voxel in a chosen \emph{basis set} and treat the coefficients of every voxel as free parameters that are fitted to the data, usually with a spatial smoothness penalty \citep{Liebi2018,Nielsen2023}. The first implementations used spherical harmonics restricted to a single symmetry axis per voxel, whose direction is optimized together with the coefficients, now called zonal harmonics (\ZH) \citep{Liebi2015,Liebi2018,Carlsen2024}. This was extended to spherical harmonics (\SH) without a symmetry assumption \citep{Nielsen2023}, and to a grid of Gaussian radial basis functions on the sphere (Gaussian kernels, \GK) for textures whose angular structure is too complex for a low-order expansion \citep{Nielsen2024}. A second-rank tensor per voxel, the model of the fast iterative reconstruction tensor tomography (IRTT) algorithm, is the special case of lowest order \citep{Gao2019}. The \texttt{mumott} package \citep{mumott} provides these, together with a nearest-neighbor representation that reimplements the idea of \citet{Schaff2015}. Each has its advantages and drawbacks, and the user must choose between them for every sample: \ZH, for instance, work well where fiber symmetry is justified and reduce reconstruction artifacts, at the price of a single main orientation per voxel \citep{Carlsen2024}.

Imposing symmetry is one way of constraining the missing wedge. It is also used for X-ray diffraction in texture tomography, where the crystal symmetry is imposed and yields the full orientation distribution function of the underlying crystalline structure \citep{Frewein2024}. For SAXS, however, it presupposes prior knowledge of the sample and cannot represent voxels in which several orientations meet, or where the symmetric assumptions do not hold. The same applies for sophisticated regularizers, whose parameters have to be adjusted for each sample. Whatever the choice, a voxel-wise model has no capacity to reason about what it did not measure: in the directions that the wedge removes the data constrain nothing, so the result is decided by priors, whether the regularizer or the symmetry assumption. In our experiments this is typically an over-smoothed, systematically underestimated intensity. The missing information has to come from somewhere, and in a voxel-wise parameterization there is nowhere for it to come from.

Our starting point is that a similar problem has been studied in computer vision. A neural radiance field (NeRF) \citep{Mildenhall2020} reconstructs a three-dimensional scene from photographs taken from different viewing directions. What makes this hard is that the appearance of a point depends on the direction from which it is seen: a shiny or translucent surface changes color and brightness as the viewpoint moves. A NeRF therefore does not assign one color to each point of the scene but a function of the viewing direction, the radiance emitted or reflected by that point, and it recovers these functions from the photographs, each of which only samples them along one direction. Strip away the rendering specifics and the object being recovered is a field of functions on the sphere, observed through directional projections: the same mathematical structure as a \SWASTT volume, with the RSM in place of the radiance function.

A NeRF represents this field with a coordinate network, a neural network that takes a position in space as its input and returns the value of the field there, and that is trained directly against the observations. Encoding the position into a set of features before it enters the network \citep{Tancik2020,Sitzmann2020}, for instance with the multiresolution hash encoding of \citet{Mueller2022} (Methods), lets it capture fine spatial detail and makes the representation compact and fast to train. Such representations have proven most valuable in the sparse, limited-view setting, where classical per-voxel methods degrade badly and the bias of the representation toward spatially coherent solutions does real work: \citet{Zha2022} showed that a hash-encoded neural field reconstructs cone-beam CT from far fewer projections than classical methods require (see also \citealp{Ruckert2022}). That is precisely the \SWASTT regime. Our forward model differs fundamentally, since the measurement is an angularly resolved scattering pattern and not an attenuation integral, but the motivation is the same.

Here, we recast \SWASTT reconstruction as the training of an implicit neural field. A network maps the coordinates of each voxel to the spherical-harmonic coefficients of its RSM. The network is trained from scratch on the data of one scan: there is no training set, no pretraining and no learned prior, and nothing is transferred between samples, so ``training'' here only means optimizing a parameterization of the coefficient field against the measured projections. Because neighboring voxels are decoded from shared parameters, the representation ties the sample together spatially: a direction that is unconstrained at one voxel is constrained at its neighbors, and the network must find a solution consistent with both. This is where the robustness to the missing wedge comes from, and a per-voxel model cannot express it. This coupling is an implicit regularization: an explicit regularizer could achieve a similar effect, but its form and weight would have to be chosen for every sample, whereas here it comes with the representation and nothing has to be tuned.
The same coupling should also help when the acquisition is sparse, a limitation of a different kind (how densely the reachable orientations are sampled, not which ones are reachable): a direction that few projections constrain at one voxel is supported by those that constrain it at its neighbors. We test both effects in this paper, the missing wedge and the sparse acquisition, and find that the representation helps in both.
We reimplemented the \texttt{mumott} forward operator in PyTorch, with the physical model unchanged but differentiable and running on the GPU, so that the network is trained end-to-end against the measured projections. We deliberately present the method without explicit regularization and without a symmetry assumption, which removes the need to choose a regularization weight for every sample and should make it usable by less experienced users.

We call our new method Neural Tensor Tomography (\methodname). We evaluate it on seven datasets: three simulated phantoms with exact ground truth and four published experimental datasets (SAXS and WAXS) of trabecular bone, two further biominerals (snail shell and tooth) and a steel alloy, which we score on projections held out of the training data, including the projections of the highest tilt level. We compare it with the spherical-harmonic, Gaussian-kernel and zonal-harmonic basis sets of \mumottver, all without explicit regularization, and use the same configuration of \methodname\ on every dataset, apart from the band limit.

\methodname\ recovers the orientation of the nanostructure more accurately than the basis sets of \mumottver\ on all three phantoms, with an orientation error lower by a factor of \gtOrientRatioM{}, \gtOrientRatioT{} and \gtOrientRatioW{}, and it remains ahead when the regularization of the baselines is tuned against the ground truth (Appendix~\ref{sec:si-tuned}). On the experimental data it predicts held-out projections best in six of seven tests and is tied with the zonal harmonics in the seventh, it gives the most consistent orientations across the two mounts of the trabecular bone, and it reaches the quality that the best baseline obtains with all the projections using \spFactorM, \spFactorT\ and \spFactorW\ times fewer of them on the three phantoms. It does so without regularization and without a symmetry assumption, so that no regularization weight has to be chosen for each sample. Taken together, the results address three practical barriers between \SWASTT\ and routine use for characterizing the orientation of nanostructure: the missing-wedge blind spot that limits every single-mount acquisition and complicates interpretation, the beamtime cost of sampling the reachable orientations densely, and a reconstruction method that works as ``plug and play'' instead of needing expert choices and fine tuning.

\section{Results}
\label{sec:results}

We ask two questions of a reconstruction: does it recover the orientation and the shape of the nanostructure, and does it fill in the part of reciprocal space that the acquisition could not measure. For simulated phantoms the truth is known, so we compare the reconstruction with it directly. For experimental data there is no truth to compare with, so we test what any correct reconstruction must be able to do: predict measurements it has never seen. Throughout, all methods reconstruct at the same band limit on a given dataset and are given identical data. The baselines are the spherical-harmonic (\SH), Gaussian-kernel (\GK) and zonal-harmonic (\ZH) basis sets of \mumottver, run with \texttt{mumott}'s own projector and its default solver tolerances, and without any regularization term; \methodname\ uses one configuration on every dataset (Methods). No method uses explicit regularization: it can improve any of them, but its strength is dataset dependent and hard to choose, so we compare the plain methods; on the phantoms, where the ground truth makes tuning possible, we also compare with baselines whose regularization is tuned (Appendix~\ref{sec:si-tuned}). The metrics are defined in Appendix~\ref{sec:metrics}; in short, orientation error measures how well the principal axis of each voxel is recovered, RSM correlation how well the angular shape of its RSM is recovered, and the relative-anisotropy error (RA MAE) how well the degree of orientation is recovered.

\subsection{Reading the reconstructions}
The clearest way to see the effect of the missing wedge is to look at a single RSM-location that is underconstrained. Contracting the coefficient field by evaluating the spherical-harmonic basis at one RSM-location $\qvec$ collapses it to a scalar volume $I_{\qvec}(\rvec)$: the spatially resolved intensity scattered along that location. Different RSM-locations are constrained by the data to very different degrees (Fig.~\ref{fig:wedge-explainer}).
With a \SI{45}{\degree} tilt limit, some are probed over a full arc of sample orientations, while others, those lying near the plane that the goniometer cannot bring into the beam, are probed over only part of that arc, and it is there that a reconstruction has to fill a missing wedge.

\begin{figure*}[t]
\centering
\includegraphics[width=0.92\textwidth]{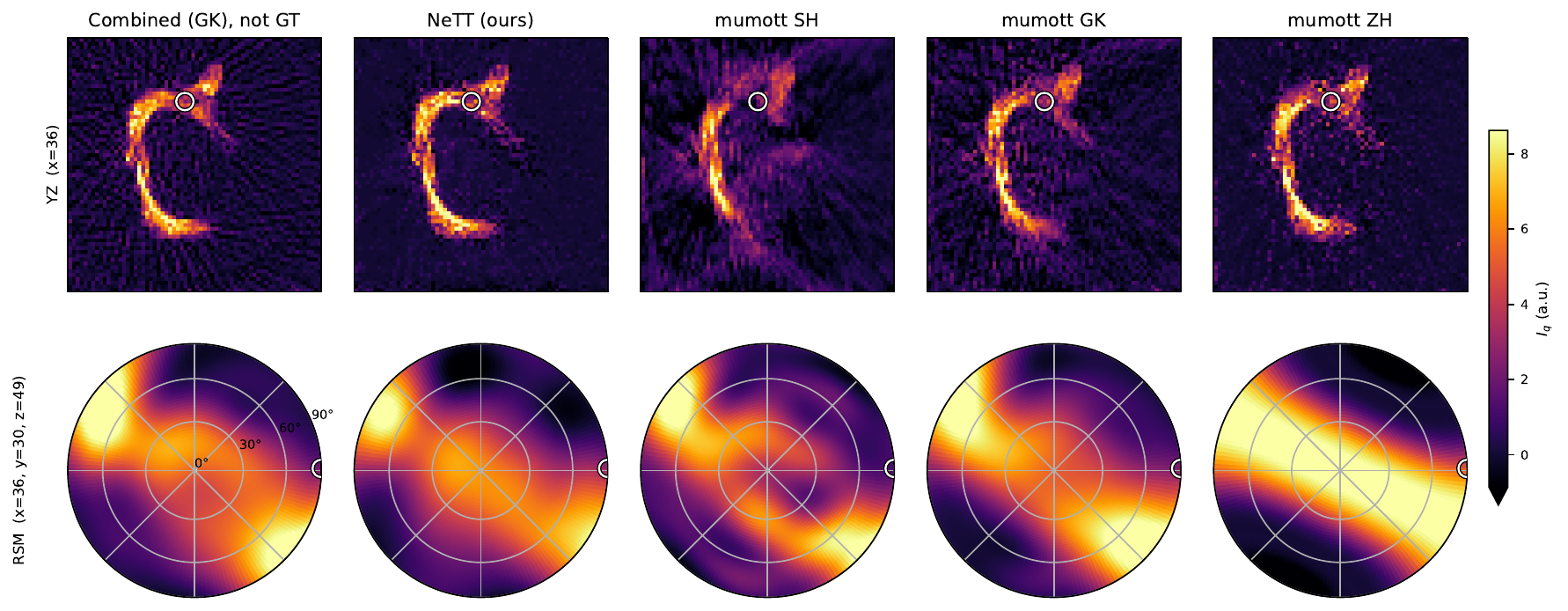}\\[4pt]
\includegraphics[width=0.48\textwidth]{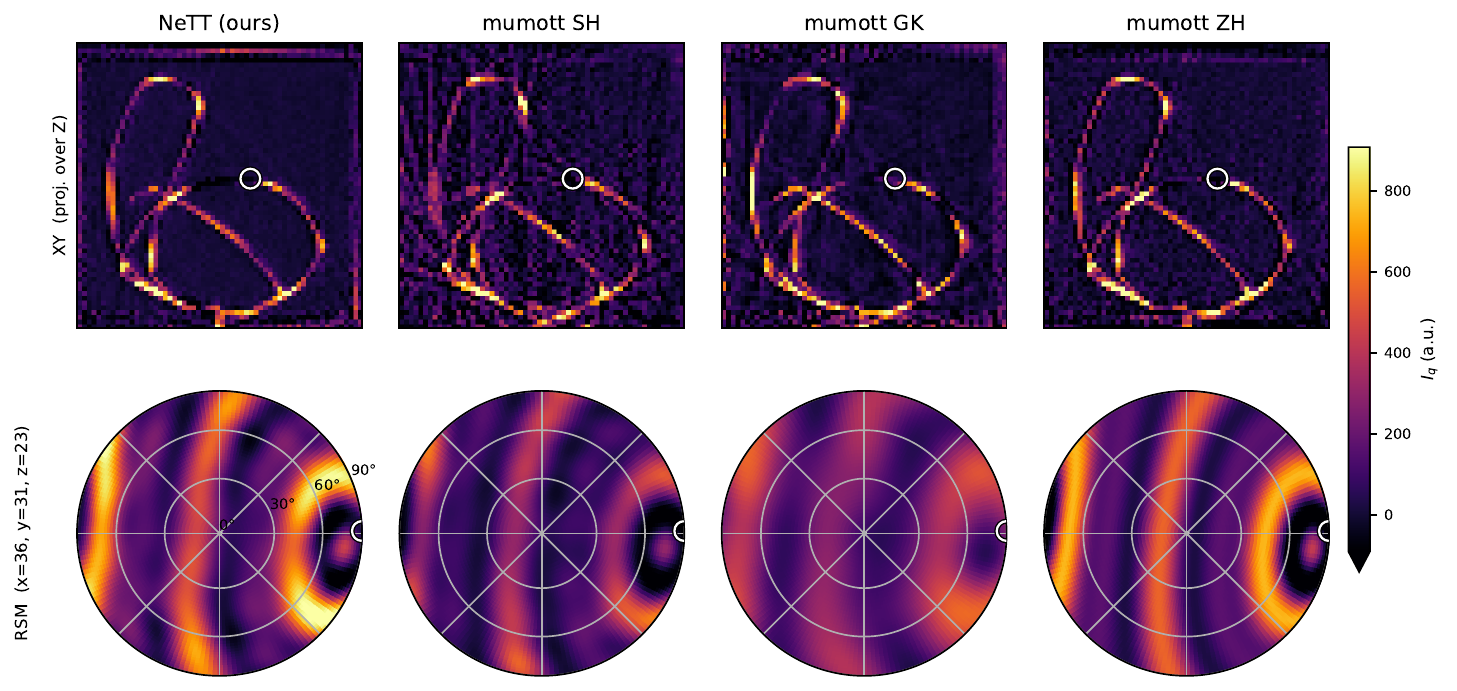}\hfill
\includegraphics[width=0.48\textwidth]{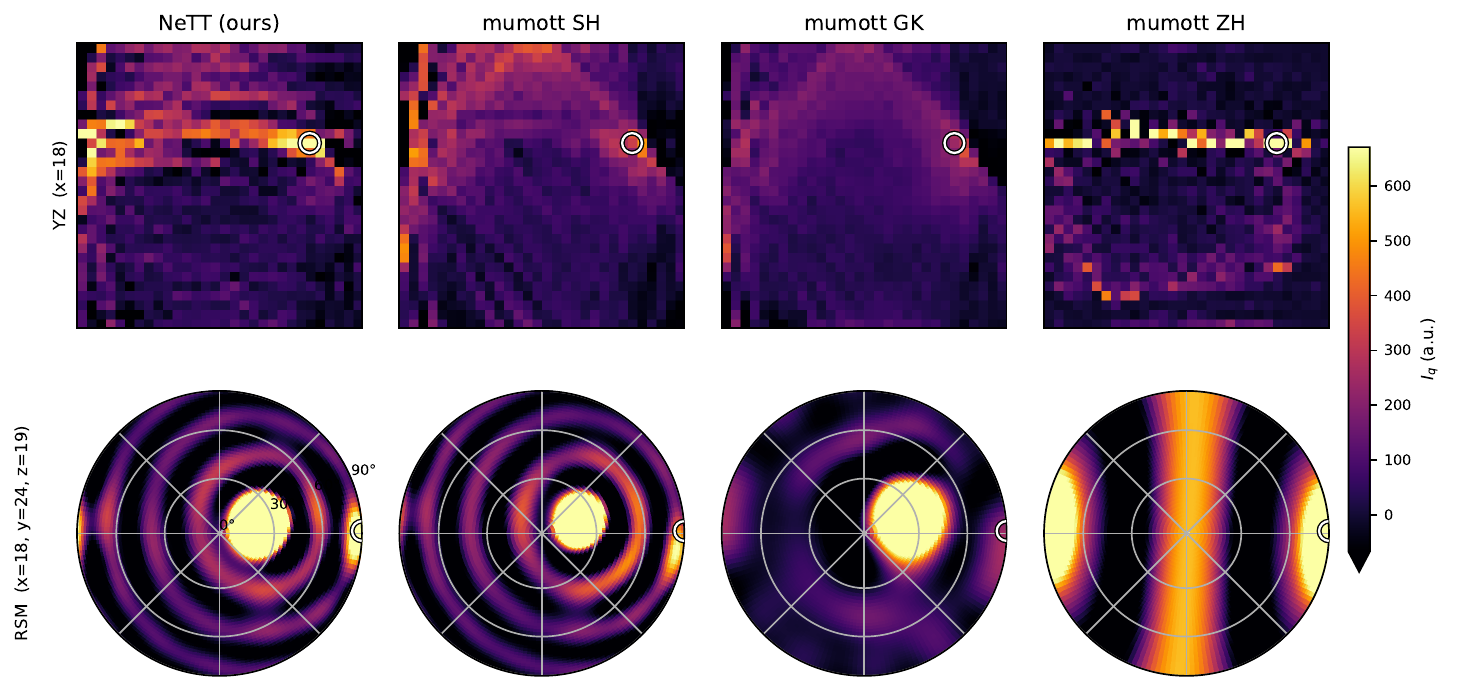}
\caption{Experimental data at the RSM-location with the largest missing wedge (missing arc \SI{180}{\degree} for the bone and the steel wire, \SI{160}{\degree} for the beaver tooth). Each panel shows one sample: the scalar volume at that RSM-location (top row; a slice for the bone and the tooth, a projection for the steel wire) and the pole figure of the RSM of the voxel marked by a circle (bottom row), with one column per method (\methodname, \SH, \GK, \ZH) on a color scale shared within the panel. Trabecular bone (top; reconstructions from the \texttt{main} mount) has an additional first column, the combined two-mount reconstruction (\GK, a visual anchor, not a ground truth). Steel wire: bottom left; beaver tooth: bottom right. Aragonite is in Appendix~\ref{sec:app-qual}.}
\label{fig:real}
\end{figure*}

All the figures of reconstructions below use the same format. One chosen RSM-location $\qvec$ (marked by a circle in the pole figure) and the scalar volume it induces are shown as a single slice through the reconstructed volume (a projection for the steel wire, whose thin wires do not show in slices), one column per method, on a shared color scale so that the columns can be compared directly. Because the scattered intensity is non-negative, the scale is cut off just below zero, at one tenth of its maximum; lower reconstructed values are drawn in its lowest color. Below the slices, the pole figure shows the full RSM of the voxel marked in the slice, that is, the information of all RSM-locations at that voxel at a glance. The chosen RSM-location is one with a large missing wedge (a missing arc of at least \SI{160}{\degree}, among the $30$ RSM-locations used throughout), so the figures show a hard case, not a favorable one. In the panel labels, GT stands for ground truth; for the trabecular bone, the first column is a combined two-mount reconstruction using \GK, a visual anchor without missing wedge that is not an independent ground truth. The experimental data are shown in this format in Fig.~\ref{fig:real}.

\subsection{Simulated phantoms}

On the three phantoms with exact ground truth, \methodname\ has the best value on every metric (Table~\ref{tab:gt}; PSNR, SSIM and NRMSE of the isotropic volume are in Appendix~\ref{sec:si-iso}). The most telling number is the orientation error, which is the quantity a tensor tomography experiment exists to measure: \methodname\ reduces it with respect to the best baseline by a factor of \gtOrientRatioM{}, \gtOrientRatioT{} and \gtOrientRatioW{} on \texttt{nielsen-m}, \texttt{nielsen-t} and \texttt{nielsen-mammoth}. The variation across four independent runs of \methodname\ is much smaller than these differences, and the best baseline is not the same on every phantom (Table~\ref{tab:gt}), so the improvement does not depend on a fortunate choice of basis set. It also does not depend on the absence of regularization: choosing the Laplacian weight of \SH\ and \GK\ separately for each phantom and metric against the ground truth, which no user can do, lowers their best orientation errors only to $4.1^\circ$, $23.7^\circ$ and $21.7^\circ$, still $1.6$, $1.4$ and $2.5$ times those of \methodname, which uses one configuration and no regularization (Appendix~\ref{sec:si-tuned}).

\begin{figure*}[t]
\centering
\includegraphics[width=0.92\textwidth]{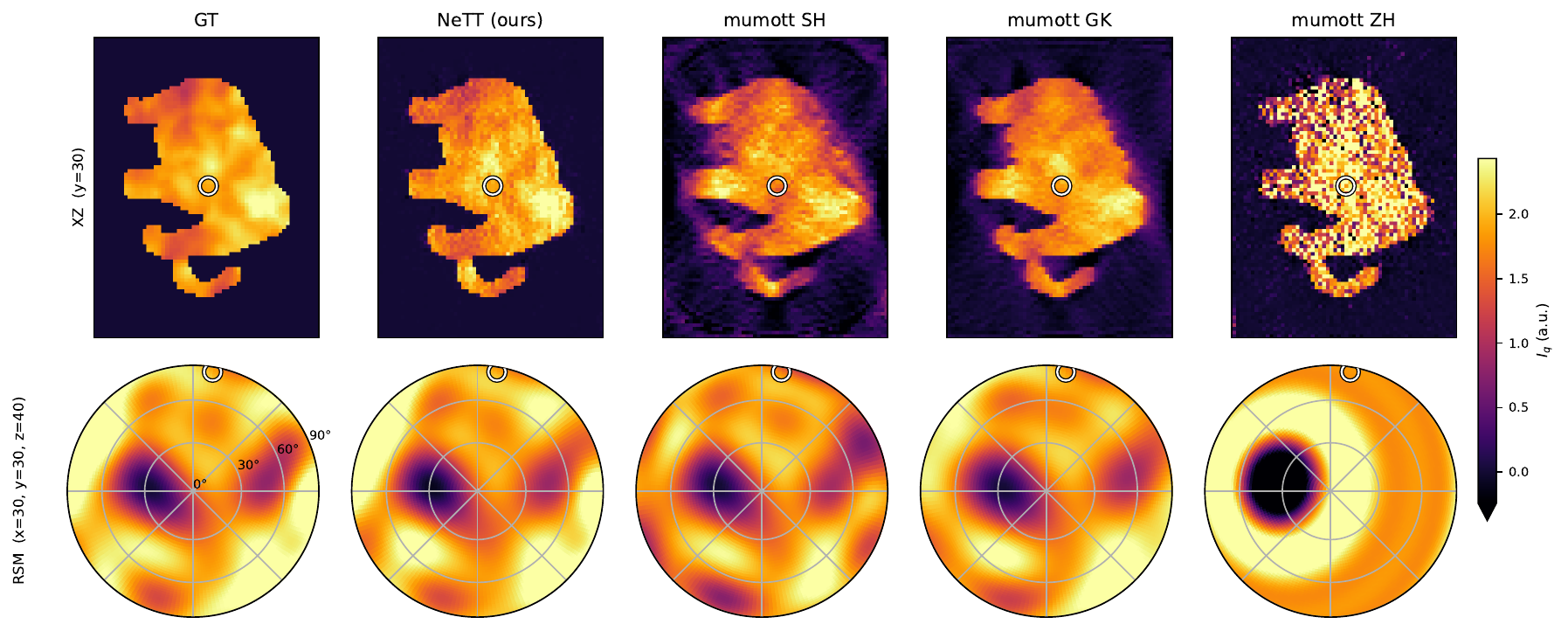}\\[2pt]
\includegraphics[width=0.92\textwidth]{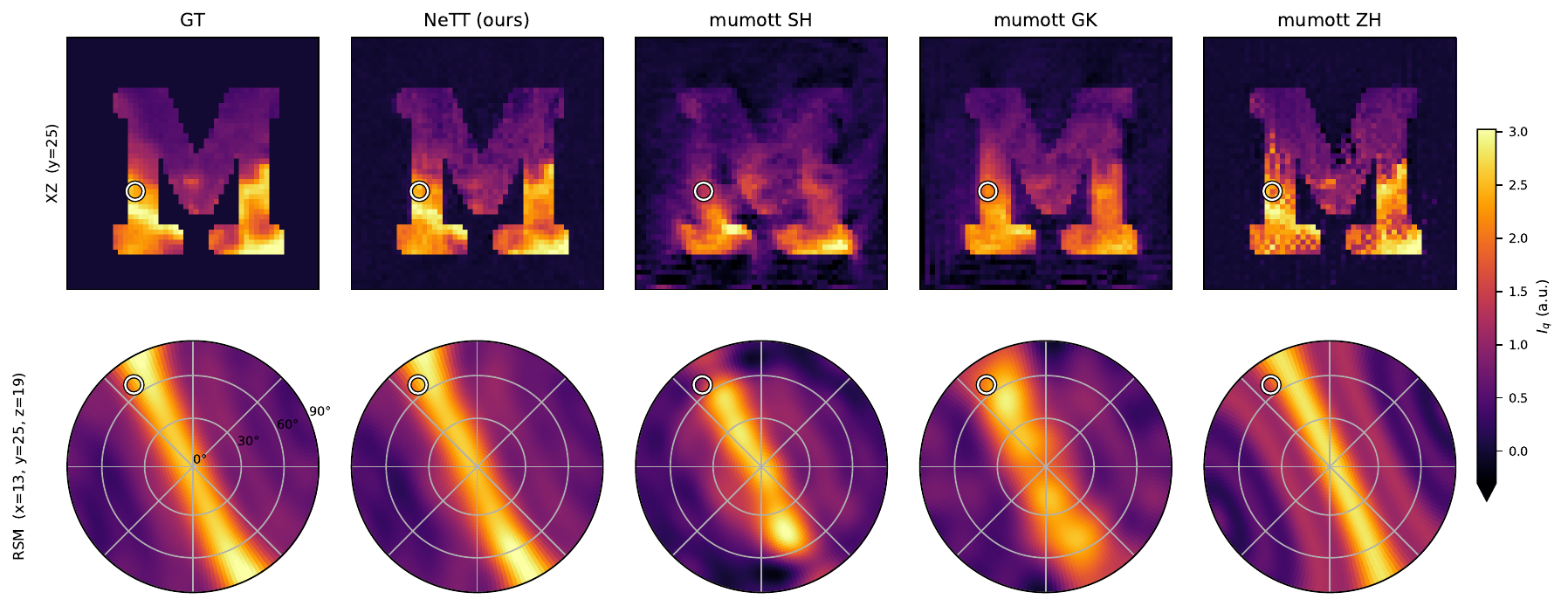}
\caption{\texttt{nielsen-mammoth} (top) and \texttt{nielsen-m} (bottom) along an RSM-location with a large missing wedge (missing arc \SI{179}{\degree} and \SI{161}{\degree}, respectively). Left to right: ground truth, \methodname, \SH, \GK, \ZH. \texttt{nielsen-t} is in Appendix~\ref{sec:app-qual}.}
\label{fig:phantoms}
\end{figure*}

The reconstructions show where the improvement comes from (Fig.~\ref{fig:phantoms}). We select an RSM-location with a large missing wedge and show the scalar volume it induces. There the data constrain the volume only partially, and \SH\ loses much of the internal contrast of the object and leaks intensity beyond its boundary, \GK\ keeps the outline but under-estimates the intensity in the interior, and \ZH\ is speckled, whereas \methodname\ is closest to the ground truth. The reason is that neighboring voxels are decoded by shared parameters: an RSM-location that the data do not constrain at one voxel is constrained by its neighbors, which a voxel-wise representation cannot express.

To confirm that the improvement is due to this neural implicit representation, we replaced the network by free per-voxel spherical-harmonic coefficients, optimized with the same forward model, loss, optimizer and schedule (Appendix~\ref{sec:app-control}). The orientation error rises to $7.9^\circ$, $22.2^\circ$ and $40.7^\circ$, against \gtOrientNettM$^\circ$, \gtOrientNettT$^\circ$ and \gtOrientNettW$^\circ$ for \methodname. The forward model, the loss and the optimizer are therefore not what makes the difference; the shared representation is.

\begin{table}[t]
\centering
\caption{Simulated phantoms with exact ground truth. \methodname: mean $\pm$ standard deviation over four independent runs; the \mumottver\ baselines are deterministic. Best value per column in bold (lowest mean; highest for correlation). PSNR, SSIM and NRMSE are in Appendix~\ref{sec:si-iso}.}
\label{tab:gt}
\footnotesize\setlength{\tabcolsep}{3pt}
\fittable{\input{tables/tab_gt_main.tex}}
\end{table}

\subsection{Experimental data}

Without a ground truth, we score a reconstruction on a \emph{holdout}: projections that were measured but excluded from the optimization. The reconstruction is projected through the geometry of the held-out measurements and the result is compared with what was actually measured, as the normalized root-mean-square error (NRMSE) of the projections. A low error means that the reconstruction describes the sample correctly at orientations that it has never seen. On the phantoms, where the truth is known, the same test selects \methodname\ as the best method on all three (Appendix~\ref{sec:si-phantom-holdout}), although it does not reproduce the order of the baselines. The choice of which projections to hold out determines what is tested.

A \emph{random holdout} (\SI{15}{\percent} of the projections, drawn uniformly at random) leaves out projections that lie between measured ones. Predicting them tests how faithfully a reconstruction interpolates to unseen directions, but not whether it can fill the missing wedge. 
To test that directly, we make the problem harder: in a \emph{high-tilt holdout} we remove all the projections of the highest tilt level (\SIrange{10}{14}{\percent} of the projections, Table~\ref{tab:real}), which carves a larger missing wedge out of the acquisition: the maximal tilt drops from \SI{45}{\degree} to \SI{37.5}{\degree} for the steel wire, to \SI{37.5}{\degree} for aragonite, and to \SI{32}{\degree} for beaver tooth, so the unmeasured range of tilts grows by \SIrange{6.5}{8}{\degree}. Every method then reconstructs the sample from the remaining, more wedge-limited data, and we evaluate how well each one predicts the removed projections, which were measured but were not part of the optimization. A lower error means a better recovery of the missing wedge. The trabecular bone offers this test without removing anything: it was measured in two mounts, and each mount contains projections that fall in the missing wedge of the other. We reconstruct from one mount, predict the other mount's measurements in its own geometry, and report the average of both directions (cross-mount).

\methodname\ has the lowest mean error in six of the seven columns of Table~\ref{tab:real} and is indistinguishable from \ZH\ in the seventh, the bone cross-mount test. The two fronts separate the methods differently. On the random holdout several baselines are close, and the closest one changes with the dataset (\ZH\ on the steel wire, \SH\ on aragonite and beaver tooth): a held-out projection of this kind lies close to measured ones, so it can be predicted almost by interpolation and different representations reach similar errors; \methodname\ is nevertheless ahead by \rlSteelRandGain\,\%, \rlAragRandGain\,\% and \rlBeavRandGain\,\% over the best baseline on the steel wire, aragonite and beaver tooth. On the high-tilt holdout the picture depends on the dataset: the gap to the best baseline grows on aragonite, from \rlAragRandGain\,\% to \rlAragHighGain\,\%, so there \methodname\ predicts the wedge clearly better than the others; it shrinks on the steel wire (from \rlSteelRandGain\,\% to \rlSteelHighGain\,\%, best baseline \ZH) and on beaver tooth (from \rlBeavRandGain\,\% to \rlBeavHighGain\,\%, best baseline \SH), where the best baseline predicts the wedge about as well as \methodname. On the bone, the cross-mount error of \methodname\ is \rlBoneCrossGainSH\,\% lower than \SH\ and \rlBoneCrossGainGK\,\% lower than \GK. Splitting the projections of the other mount into those that the training mount could have measured and those outside its reachable range (Appendix~\ref{sec:si-split}) shows that \SH\ and \GK\ lose most on the projections outside the tilt range of the training mount.

\ZH\ is the closest baseline on the steel wire and on the bone, and this is by design. A steel wire has a fiber symmetry, and the collagen fibrils of bone are approximately symmetric about the fibril axis at this length scale which is what \ZH\ assumes; in a low-$q$ range that excludes the collagen meridional peak, the RSM of trabecular bone has been reported to have fiber symmetry from the equatorial diffuse scattering of the mineral \citep{Nielsen2023}. Where the assumption holds, the prior can fill the missing wedge. \ZH\ is within \rlSteelHighGain\,\% of \methodname\ on the high-tilt holdout of the steel wire and indistinguishable from it on the bone. \methodname\ reaches the same accuracy without this assumption and without a first reconstruction with another basis set to initialize the symmetry axes, as \ZH\ requires. Symmetry assumptions of this kind could also be incorporated into \methodname; this is however beyond the scope of this paper. Where the assumption does not hold, \ZH\ degrades badly: on \texttt{nielsen-mammoth} and \texttt{nielsen-t} its RSM correlation is \gtCorrZHW\ and \gtCorrZHT\ and its orientation error \gtOrientZHW$^\circ$ and \gtOrientZHT$^\circ$, worse than \SH\ and \GK\ on both, and on the random holdout of aragonite and beaver tooth its error is \rlAragRandZH\ and \rlBeavRandZH, against \rlAragRandNett\ and \rlBeavRandNett\ for \methodname. A prior that is wrong is worse than no prior, whereas \methodname\ needs none.

When a remount is available, the wedge recovery can also be checked on the recovered orientations themselves, which complements the high-tilt holdout. The two mounts of the trabecular bone remove two different wedges, so the orientations induced by a well recovered missing wedge should not depend much on which wedge was removed: if a method filled the wedge correctly, the orientations obtained from the \texttt{main} mount, from the \texttt{remount} and from the combined acquisition (which contains no missing wedge) would agree with each other. We therefore measure, for each method, the mean angle between the principal orientations of these reconstructions: the smaller the angle, the less the answer depends on the mount, and the closer the single-mount reconstruction is to the one without a missing wedge. \methodname\ (one run) is the most consistent in all three comparisons: \SI{\agrNettMR}{\degree} (main--remount), \SI{\agrNettMC}{\degree} (main--combined) and \SI{\agrNettRC}{\degree} (remount--combined), against \SI{\agrSHMR}{\degree}, \SI{\agrSHMC}{\degree} and \SI{\agrSHRC}{\degree} for \SH, \SI{\agrGKMR}{\degree}, \SI{\agrGKMC}{\degree} and \SI{\agrGKRC}{\degree} for \GK, and \SI{\agrZHMR}{\degree}, \SI{\agrZHMC}{\degree} and \SI{\agrZHRC}{\degree} for \ZH; only \GK\ comes close, in the remount--combined comparison.

Taken together, these tests lay out what we ask of a reconstruction that fills the missing wedge: it should describe the measured data, predict held-out projections inside a wedge that it has never seen, and give the same orientations whatever wedge was removed. \methodname\ has the lowest error, or is indistinguishable from the best method, in all of them.

\begin{table}[t]
\centering
\caption{Experimental datasets: NRMSE on holdout projections not used for the optimization (lower is better). \emph{Random}: \SI{15}{\percent} of the projections. \emph{High-tilt}: all projections of the highest tilt level (steel wire 21 of 211, maximal tilt \SI{45}{\degree}$\to$\SI{37.5}{\degree}; aragonite 24 of 233, \SI{44}{\degree}$\to$\SI{37.5}{\degree}; beaver tooth 31 of 225, \SI{40}{\degree}$\to$\SI{32}{\degree}). \emph{Cross-mount}: trabecular bone, reconstruct from one mount and predict the other, averaged over both directions. \methodname: mean $\pm$ standard deviation over independent runs; baselines deterministic. Lowest mean in bold.}
\label{tab:real}
\footnotesize\setlength{\tabcolsep}{2pt}
\fittable{\input{tables/tab_real.tex}}
\end{table}
 
\subsection{Reconstructing with fewer projections}
\label{sec:sparsity}

A tensor tomography experiment takes many hours of expensive beamtime, and there is so far no rule that tells when enough projections have been gathered. A method that obtains a good reconstruction from fewer projections shortens the experiment; a method that gives a better reconstruction whatever the density of the acquisition is useful even when the acquisition is dense. We expect \methodname\ to do both following the results from~\citep{Zha2022}. We test this on the three phantoms by removing projections at random, down to \SI{20}{\percent} of the acquisition (\SI{10}{\percent} for \texttt{nielsen-m} and \texttt{nielsen-mammoth}), and optimizing every method from scratch at every level of sparsity.

\begin{figure*}[t]
\centering
\includegraphics[width=0.95\textwidth]{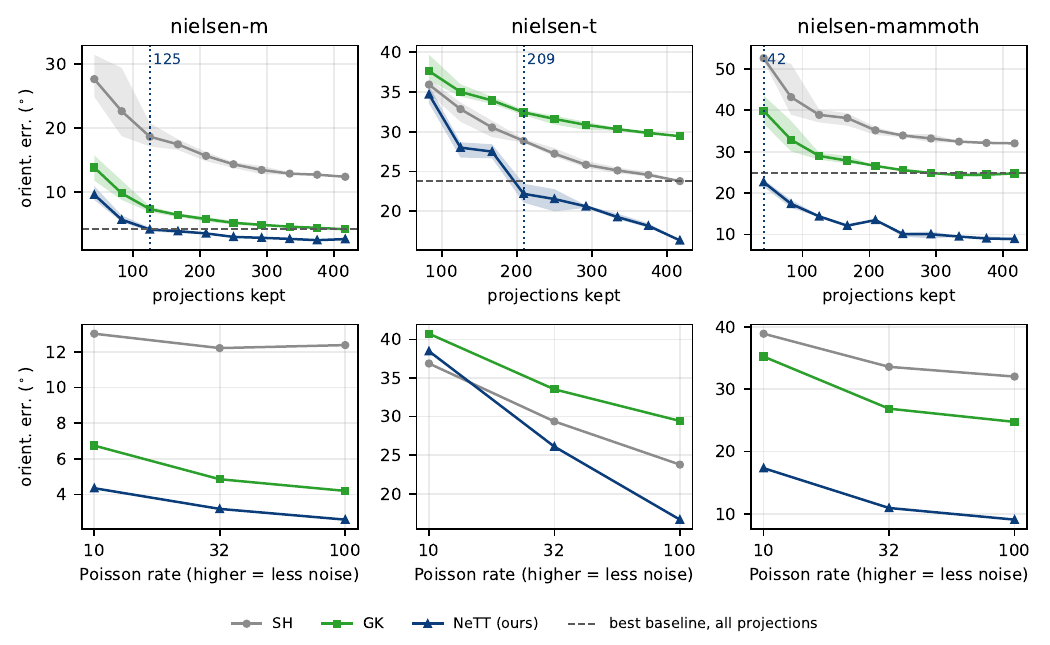}
\caption{Orientation error against the number of projections retained (top) and against the shot-noise level (bottom), one column per phantom. Top: $417$ projections in the full acquisition; projections are removed at random and cumulatively, in steps of \SI{10}{\percent} of the acquisition, and every method is optimized from scratch at every level with an unchanged configuration; lines: mean over three independent random removal orders; bands: min--max across them; dashed: best baseline given all projections; dotted: fewest projections with which \methodname\ has a lower orientation error than that line. Bottom: Poisson rate of the simulated shot noise (a higher rate is less noise; the highest rate is the level used in Table~\ref{tab:gt}); single run per level and method.} 
\label{fig:robustness}
\end{figure*}

On all three phantoms the mean orientation error of \methodname\ is lower than that of both baselines at every level (Fig.~\ref{fig:robustness}, top row); the RSM correlation shows the same ordering (Appendix~\ref{sec:si-corr}). A more useful way to read the figure is to ask how many projections \methodname\ needs to match what the best baseline achieves with all of them (dashed line). \methodname\ reaches that error with \spCrossM, \spCrossT\ and \spCrossW\ projections (dotted lines) on \texttt{nielsen-m}, \texttt{nielsen-t} and \texttt{nielsen-mammoth}, that is, with \spFactorM, \spFactorT\ and \spFactorW\ times fewer projections than the 417 of the full simulated acquisition. The factor depends on the sample, so it cannot be turned into a general sampling rule, but it shows that the acquisition can be shortened considerably without losing quality.

We tested the robustness to noise in the same way, at three pre-simulated levels of shot noise, indexed by a Poisson rate (a lower rate is noisier), with an unchanged configuration and the same number of projections (Fig.~\ref{fig:robustness}, bottom row). \methodname\ has the lowest orientation error at every noise level on \texttt{nielsen-m} and \texttt{nielsen-mammoth}, and at the two cleaner levels on \texttt{nielsen-t}; at the noisiest level of \texttt{nielsen-t}, \SH\ is slightly better.

\section{Discussion}

The missing wedge is a property of the instrument, not of the sample, and it cannot be removed without doubling the measurement. What can be done is to compensate for it during the reconstruction, and our results indicate that the choice of representation has a strong influence on how well. Fitting the spherical-harmonic expansion as a neural field instead of voxel by voxel lowers the orientation error on all three phantoms with exact ground truth: by a factor of $1.3$ to $4.6$ with respect to the same expansion with free per-voxel coefficients, fitted with the same forward model, loss, optimizer and schedule (the control of Appendix~\ref{sec:app-control}), and by a factor of \gtOrientRatioT{} to \gtOrientRatioW{} with respect to the best baseline of \mumottver. The gains are concentrated where the data constrain the RSM only partially, and the shared representation is therefore what matters, not the schedule or the optimizer. On the experimental data, where no ground truth exists, \methodname\ predicts held-out projections best in six of seven tests and its reconstructions of the bone orientations depend least on which wedge was removed.

Which baseline is best changes from dataset to dataset. Among the basis sets of \mumottver, \GK\ has the lowest orientation error on \texttt{nielsen-m} and \texttt{nielsen-mammoth}, \SH\ on \texttt{nielsen-t}, \SH\ again predicts the randomly held-out projections best on aragonite and beaver tooth (on the high-tilt holdout \ZH\ is the best baseline on aragonite), and \ZH\ is the best on the steel wire and on the bone, where its fiber-symmetry assumption holds. Without a ground truth, a user cannot know in advance which one to trust, and would have to run all of them and compare the results. \methodname\ matches or improves on the best of them in every case, with one configuration and no choice of algorithm: where a symmetry assumption holds it reaches the accuracy of \ZH\ without making it, where the standard methods already predict the held-out projections well, as on beaver tooth, it loses nothing, and where they struggle it improves on all of them, as on the phantoms and on aragonite. On the experimental data the comparison rests on held-out projections, a larger artificial wedge and the agreement of two mounts, because a ground truth exists only for phantoms.

What the method offers in practice follows from this. The shared parameters act as an implicit regularizer; an explicit one could do something similar, but its form and weight would have to be chosen for every sample, which is the choice that \methodname\ avoids. On the phantoms, where the weight of the baselines can be tuned against the ground truth, \methodname\ remains ahead (Appendix~\ref{sec:si-tuned}). The expansion places no restriction on the shape of the RSM, so there is no basis set and no symmetry assumption to decide on and no regularization weight to find, which should also make it usable by less experienced users. The one parameter that remains for the user is the band limit $\ellmax$, which follows the angular complexity of the sample (from 2 to 12 in this paper) and is set to the same value for all methods. The sparse-acquisition experiment shows that the same representation reaches the quality of the best baseline with all projections from a fraction of them on the phantoms. How large the fraction is depends on the sample, so empirical sampling rules remain necessary when planning an experiment. A natural next step is online reconstruction during the measurement, to decide when enough projections have been recorded. For materials studies, this matters most where the geometry cannot be improved: a sample that cannot be remounted, or an environment such as a mechanical testing rig that restricts the tilt further than the goniometer does, leaves a missing wedge that the reconstruction has to deal with. Fewer projections also shorten the measurement, which allows more samples, or more states of the same sample, within a given beamtime. A better reconstruction also makes a more demanding analysis of the RSM possible: after a missing wedge the main orientation and simple scalar descriptors can still be retrieved \citep{Nielsen2024}, but extracting several orientations per voxel, or shape information separated from the orientation distribution \citep{Rensmo2026}, requires the angular structure of each voxel to be reliable and not only its principal axis.

Several extensions follow from our new representation. Symmetry assumptions of the kind that \ZH\ imposes could be incorporated into the network. Also, the restriction to one momentum-transfer shell is not fundamental, because the network can be conditioned on the shell as well as on the position, so that shells share the spatial feature grid. In preliminary experiments outside the scope of this paper, a joint model trained across several shells reconstructed shells that were excluded from the training nearly as well as the included ones, which suggests that the coupling between shells is a further source of implicit prior. Reconstructing several diffraction peaks together is already established in texture tomography, where the peaks are tied together by the crystal symmetry, and peaks of different lattice planes, which probe different RSM-locations, can compensate each other's missing wedge \citep{Frewein2024}; here the coupling would come from the shared network instead, without a crystallographic model. Whether a fully volumetric, directional and radial reconstruction helps with the missing wedge itself and not only with data efficiency is the extension that we consider most worth pursuing.

In summary, representing the reciprocal-space map of every voxel through a shared neural field turns the missing wedge from a limit of the acquisition into a problem that the reconstruction can compensate for: it recovers the orientation of the nanostructure inside macroscopic samples more accurately than the standard basis sets, from fewer projections and without choices left to the user.

\section{Methods}
\label{sec:methods}

\subsection{Reconstructions and the forward model}

A \SWASTT experiment measures, for every sample orientation and every position of the raster scan, how much radiation is scattered into each azimuthal segment of the detector. The quantity to be reconstructed is a field: at each voxel $\rvec$, a function $I(\rvec,\qvec)$ that gives the scattered intensity as a function of the RSM-location $\qvec$ on the unit sphere. Scattering patterns are centrosymmetric, so this function is even, and it is expanded in real spherical harmonics $Y_c$ of even degree up to a band limit $\ellmax$,
\begin{equation}
I(\rvec,\qvec) = \sum_{c=1}^{M} u_c(\rvec)\, Y_c(\qvec), \qquad M=\tfrac{(\ellmax+1)(\ellmax+2)}{2},
\end{equation}
with $M=45$ for $\ellmax=8$, following the notation of \citet{Carlsen2024}. The coefficient of degree $\ell=0$ is proportional to the mean scattering intensity (a conventional tomogram) and is constrained by every projection; the higher degrees carry the anisotropy and are the ones that the missing wedge leaves ambiguous. As in all \texttt{mumott} basis sets, the RSM is the restriction of the full reciprocal space to a single momentum-transfer shell, a fixed $q$ or a fixed $q$-range that isolates one length scale; a joint reconstruction across shells is a natural extension of the representation below.

A measurement is indexed by the projection $n$ (a sample orientation, a rotation $R_n$), the detector pixel $p$ of the raster scan and the azimuthal detector segment $m$. The projector $P_n$ integrates the coefficient field along the beam, and each detector segment integrates the resulting RSM over the arc $\mathcal{A}_{n,m}$ of RSM-locations that it subtends:
\begin{equation}
\begin{split}
g_{n,p,m}(u) &= \frac{1}{|\mathcal{A}_{n,m}|}\int_{\mathcal{A}_{n,m}} \sum_c (P_n u)_{p,c}\, Y_c(R_n^{\top}\qvec)\,\mathrm{d}\qvec \\
&= \sum_c B_{n,m,c}\,(P_n u)_{p,c},
\end{split}
\end{equation}
where $B_{n,m,c}$ is the precomputed quadrature of the $c$-th harmonic over segment $m$ at orientation $n$. For small-angle data the arc lies in the plane orthogonal to the beam; for wide-angle data the finite scattering angle tilts it off that plane, and $B$ is computed on the corresponding small circle of the Ewald sphere. The forward operator $u\mapsto g$ is linear and is the model implemented in \texttt{mumott}; we reimplemented it in PyTorch \citep{Paszke2019}, including the Ewald-sphere correction, so that it is differentiable and runs on the GPU. The implementation was validated against \texttt{mumott} (version 2.3) on the same geometries. It turns \SWASTT reconstruction into a standard optimization problem in an autodiff framework, in which any differentiable model can be trained through the same physics.

The missing arc of an RSM-location is the set of sample orientations that the goniometer cannot reach and at which a detector segment would pass through $\qvec$. Following \citet{Nielsen2024}, we compute it analytically from the tilt limit and the goniometer axis, and use it to rank the RSM-locations and to choose the one shown in each reconstruction figure.

\subsection{The representation}

\begin{figure*}[t]
\centering
\includegraphics[width=0.95\textwidth]{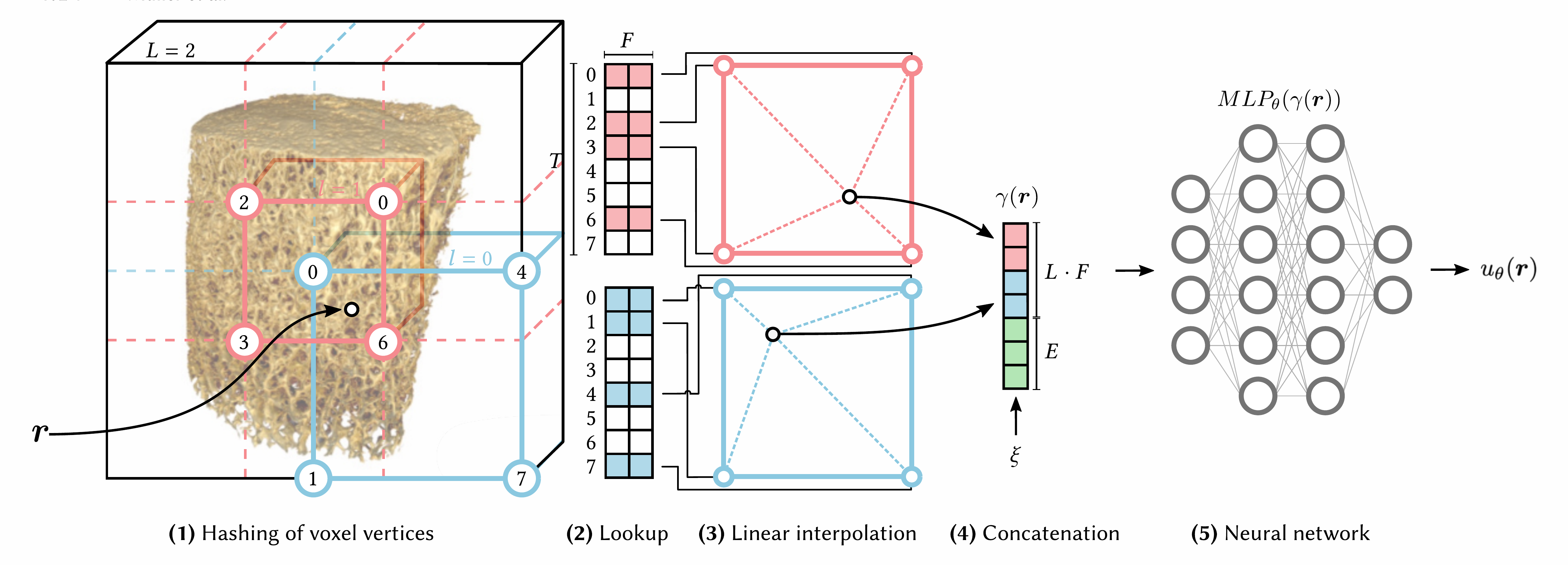} 
\caption{Representation, adapted from \citet{Zha2022}. (1) For an input position $\rvec$ the surrounding voxel is found at each of the $L$ resolution levels and the integer coordinates of its corners are mapped to table indices (hashed if the level does not fit in its table, which does not occur for the volumes of this paper). (2) The $F$-dimensional feature vector of every corner is looked up in the table of that level and (3) interpolated linearly according to the position of $\rvec$ inside the voxel. (4) The interpolated features of all levels are concatenated with the raw coordinate to form $\gamma(\rvec)$, which (5) is decoded by the MLP and the linear readout $W$ into the spherical-harmonic coefficients. Gradients flow back through the interpolation into the looked-up corner features, which neighboring voxels share.}
\label{fig:hashenc}
\end{figure*}

The coefficient field is parameterized by a network that takes the position of a voxel and returns its $M$ coefficients (Fig.~\ref{fig:hashenc}),
\begin{equation}
u_\theta(\rvec) = s \odot \sigma\!\big( W\,\mathrm{MLP}_\theta(\gamma(\rvec)) \big).
\end{equation}
The position is normalized to the unit cube (isotropically, so that a level has the same physical resolution along every axis) and encoded by a multiresolution hash encoding $\gamma$ \citep{Mueller2022}: $8$ grids of increasing resolution, each storing learnable feature vectors ($8$ features) at its corners. In the original encoding these are kept in fixed-size tables through a hash of the integer corner coordinates; for all volumes of this paper every level fits in its table, so all levels are stored densely, with a direct index and without hash collisions. The features are interpolated trilinearly at the query point and concatenated, together with the raw normalized coordinate. An MLP with two hidden layers of width $64$ and a linear readout $W$ decode them into the coefficients. The activation $\sigma$ is a softplus on the $\ell=0$ channel, since the mean intensity cannot be negative, and the identity on the others, and the fixed per-degree scale $s=1/(\ell+1)$ gives the $M$ outputs gradients of comparable magnitude. The model favors grid capacity over network capacity, as in \citet{Mueller2022}.

\subsection{Training}

Each reconstruction is an optimization from scratch for one scan, with freshly initialized parameters and no data other than that scan. With $y$ the measured data, normalized to unit mean intensity, and $w$ the per-pixel validity weights, the optimization minimizes the mean-squared error over a minibatch $\mathcal{B}$ of projections,
\begin{equation}
\mathcal{L}(\theta) = \frac{1}{|\mathcal{B}|}\sum_{n\in\mathcal{B}} \operatorname{mean}\Big(\big[w_n\odot\big(\mathcal{F}_n(u_\theta)-y_n\big)\big]^2\Big),
\end{equation}
where $\mathcal{F}_n$ is the forward operator of projection $n$.

Training the full model from a random start does not work well, because the optimizer fits high-frequency structure to noise before the coarse structure is right. We therefore grow the model along two axes, in the spirit of coarse-to-fine schedules in neural rendering \citep{Lin2021barf,Yang2023,Li2023neuralangelo}. Let $\tau=t/T$ be the training progress. \emph{Spatially}, level $j$ of the hash encoding receives the weight $\omega_j(\tau)=\mathrm{clip}\big(\tfrac{\tau}{f_{\mathrm{s}}}(L-1)-(j-1),0,1\big)$ with $\omega_0\equiv 1$ and $\mathrm{clip}(x,a,b)=\min(\max(x,a),b)$, so that the levels fade in from coarse to fine over the first fraction $f_{\mathrm{s}}$ of training. \emph{Angularly}, the degrees fade in in the order $\ell=0,2,4,\dots$ with an analogous weight $\eta_\ell(\tau)$ over the first fraction $f_{\mathrm{a}}$, so that the reconstruction starts as an isotropic tomogram and the higher degrees, which the missing wedge leaves ambiguous, are fitted last, on top of a solution that is already correct at low order.

Implementing the angular schedule by masking the unrevealed coefficients to zero fails with adaptive optimizers. While a degree is masked, the corresponding rows of the readout receive exactly zero gradient, but Adam \citep{Kingma2015} keeps one step counter per parameter tensor and increments it at every iteration; when the degree is unlocked, its rows are treated as if they had been trained all along, with stale moment estimates and without the step-size boost of fresh parameters, and the higher degrees, which carry the orientation, are the ones that suffer. We therefore remove the exact zeros. In the stochastic form of the schedule, each voxel draws $b(\rvec)\sim\mathrm{Bernoulli}(\min(\tau/f_{\mathrm{a}},1))$ independently at every iteration, and the mask applied to coefficient $c$ at that voxel is
\begin{equation}
m_c(\rvec)=\begin{cases}1 & b(\rvec)=1,\\ \eta_{\ell_c}(\tau) & \text{otherwise.}\end{cases}
\end{equation}
The reveal remains gradual in aggregate, but no parameter is frozen at exactly zero. Without this, we obtained a reconstruction that collapses to a single shared RSM shape rescaled across the volume instead of resolving the shape of each voxel. Stochastic degree schedules were found to help in sparse-view Gaussian splatting for a different reason, reduced overfitting \citep{Fang2026dropansh}.

\subsection{Configuration}

Every \methodname\ reconstruction in this paper is one optimization of $10{,}500$ iterations with one set of parameters, for small- and wide-angle data alike. We use AdamW without weight decay \citep{Kingma2015}, a peak learning rate of $3\times10^{-3}$ reached after $50$ linear warm-up iterations and followed by cosine decay to zero, a learning rate on the hash grid ten times higher than on the MLP, and a batch of $100$ projections per iteration. The hash levels are revealed over the first \SI{50}{\percent} of the iterations ($f_{\mathrm{s}}=0.5$) and the degrees, stochastically per voxel, over the first \SI{70}{\percent} ($f_{\mathrm{a}}=0.7$). The readout $W$ is initialized to zero. There is no regularization, no early stopping, no held-out data in the optimization and no fine-tuning stage. Each dataset preferred a slightly different set of parameters; we chose one set that works well across the datasets and did not tune it to any of them. The band limit $\ellmax$ is the only parameter of \methodname\ that we expose to the user. It depends strongly on the dataset, because it follows the angular complexity of the RSM, and ranges from 2 to 12 in the datasets of this paper (Table~\ref{tab:datasets}); all other parameters are fixed. \methodname\ is stochastic, so Tables~\ref{tab:gt} and~\ref{tab:real} report the mean and the standard deviation over four independent runs (one unseeded run and three seeded runs).

\subsection{Baselines}

We compare with \texttt{mumott}, the only open-source package that reconstructs a general reciprocal-space map per voxel, which contains all the published representations. Other algorithms restrict the map: IRTT to a second-rank tensor per voxel \citep{Gao2019}, and texture tomography to crystalline orientation distributions \citep{Frewein2024}. We leave out the nearest-neighbor representation of \texttt{mumott}, a fast scheme that reconstructs every RSM-location independently and is not used in practice. The baselines are the \SH, \GK and \ZH basis sets of \mumottver, run with the GPU projector of \texttt{mumott} (\texttt{SAXSProjectorCUDA}) and without any regularization term (Laplacian weight zero). The solver is the L-BFGS of \texttt{mumott} with its default tolerances (relative tolerance $10^{-3}$ on the loss and $10^{-5}$ on the gradient); only the iteration limits are raised, from the defaults of $10$ iterations and $20$ function evaluations to at most $500$ iterations and $2000$ function evaluations (for \ZH, $300$ iterations started from the \SH reconstruction). The solver stops when the loss no longer decreases by more than the tolerance, so the baselines are not iterated to the minimum of the loss. Regularization can improve any of the methods, but its best strength depends on the dataset and is hard to choose without a ground truth, so all methods are compared without it, except in Appendix~\ref{sec:si-tuned}, where the weight of \SH\ and \GK\ is tuned against the ground truth on the phantoms. All methods use the same band limit $\ellmax$ on a dataset; \GK does not take a band limit, and its reconstruction is converted to spherical harmonics of order $\ellmax$ for the evaluation. The metrics are defined in Appendix~\ref{sec:metrics}.

\subsection{Datasets}

We use seven datasets (Table~\ref{tab:datasets}) that separate exact ground truth from experimental measurement, small- from wide-angle scattering, and a measured cross-mount reference from none. The three \texttt{nielsen} phantoms \citep{Nielsen2023,ZenodoPhantoms} differ in the symmetry of their RSM: \textbf{M} is zonal (rotationally symmetric about an axis, $\ell\le 12$), \textbf{T} is a symmetric rank-2 tensor ($\ell\le 2$) and \textbf{mammoth} has unrestricted symmetry ($\ell\le 8$). Each is simulated with the standard geometry, a full rotation about the beam-orthogonal axis with the tilt limited to \SI{45}{\degree}, which gives $417$ projections over nine tilt levels with eight azimuthal detector segments; the exact coefficient field is stored with the data, and we use the realization with the lowest noise. The \texttt{steel wire} is a WAXS scan of a tangled knot of hardened steel wire \citep{Carlsen2024,ZenodoSteelWire}, azimuthally regrouped around an austenite Bragg peak; a single hot detector pixel (value $7\times10^{8}$, five orders of magnitude above all others) is masked. \texttt{Aragonite} (a piece of a snail shell, scanning WAXS) and \texttt{beaver tooth} (enamel and dentine, scanning WAXS) are public records \citep{ZenodoAragonite,ZenodoBeaverTooth}; each WAXS file holds one Bragg reflection, and we use the aragonite reflection q221 (the azimuthal bins rebinned from $96$ to $48$) and the apatite (002) reflection of the tooth. These three datasets have a one-sided tilt range, hence a real missing wedge, and no ground truth; they are scored on the holdouts defined in the Results. The \texttt{trabecular bone} is the measurement of \citet{Nielsen2024} \citep{ZenodoBone}: two acquisitions of the same sample at different mount orientations (\texttt{main} and \texttt{remount}), each with its own missing wedge, whose union has near-complete coverage. The reconstruction from the combined data is shown only as a visual anchor, because it is produced by an algorithm and is therefore not an independent truth; the quantitative evaluation uses the cross-mount test and the agreement of orientations between the reconstructions.

\begin{table}[t]
\centering
\caption{Datasets. The tilt limit is the largest tilt of the acquisition and defines the missing wedge; $\ellmax$ is the band limit used by \methodname, \SH\ and \ZH.}
\label{tab:datasets}
\footnotesize\setlength{\tabcolsep}{2.5pt}
\fittable{
\begin{tabular}{@{}lllllc@{}}
\toprule
Dataset & Type & Projections & Tilt limit & $\ellmax$ & Volume \\
\midrule
nielsen-m & simulated, zonal RSM & 417 & \SI{45}{\degree} & 12 & $50^3$ \\
nielsen-t & simulated, rank-2 RSM & 417 & \SI{45}{\degree} & 2 & $50^3$ \\
nielsen-mammoth & simulated, general RSM & 417 & \SI{45}{\degree} & 8 & $60{\times}60{\times}80$ \\
steel wire & WAXS & 211 & \SI{45}{\degree} & 12 & $60^3$ \\
aragonite & WAXS & 233 & \SI{44}{\degree} & 8 & $60^3$ \\
beaver tooth & WAXS & 225 & \SI{40}{\degree} & 12 & $30^3$ \\
trabecular bone & SAXS & $224+224$ & \SI{45}{\degree} & 8 & $66^3$ \\
\bottomrule
\end{tabular}}
\end{table}

\section*{Data and code availability}

The reconstruction code, the exact commands that reproduce every number in Tables~\ref{tab:gt} and~\ref{tab:real} and the scripts that generate the figures are available in the project repository at \url{https://github.com/SwissDataScienceCenter/NeTT}, a stand-alone code base that is compatible with \texttt{mumott} but not part of it. All data processing, including the masking of the steel-wire pixel, the rebinning of the aragonite data and the construction of the holdouts, is part of the code. All the datasets are public: the trabecular bone \citep{ZenodoBone}, the steel wire \citep{ZenodoSteelWire}, the simulated phantoms \citep{ZenodoPhantoms}, and the aragonite and beaver tooth records \citep{ZenodoAragonite,ZenodoBeaverTooth}.

\section*{Author contributions}

L.B.\ conceived the method, wrote the software, performed the experiments and the analysis, and wrote the manuscript. B.B.\ contributed to the discussion of the method and the experiments and reviewed and edited the manuscript. M.L.\ contributed the domain expertise on tensor tomography and reviewed and edited the manuscript.

\section*{Competing interests}

The authors declare no competing interests.

\section*{Use of AI tools}

Parts of the software and of the manuscript were developed with the assistance of an AI model (Claude, Anthropic). The authors reviewed all content and take full responsibility.

\section*{Acknowledgments}

This project acknowledges funding support from the SMARTT project of the Swiss Data Science Center under grant no.~CR24-13. ML acknowledges funding from the European Research Council (ERC-2020-StG 949301). Views and opinions expressed are those of the authors only and do not necessarily reflect those of the European Union or the European Research Council Executive Agency. Neither the European Union nor the granting authority can be held responsible for them.

\bibliography{paper}

\onecolumn
\appendix
\renewcommand{\thefigure}{A\arabic{figure}}
\renewcommand{\thetable}{A\arabic{table}}
\setcounter{figure}{0}\setcounter{table}{0}
\renewcommand{\thesection}{\Alph{section}}

\section{Metrics}
\label{sec:metrics}

All voxel-level metrics are evaluated inside a sample mask and at a fixed set of $K=30$ quasi-uniform RSM-locations, so that no method is favored by directions that it happens to fit well. The mask excludes the background, which is predominantly zero in the ground truth: without this, a method that recovers the object well but reconstructs spurious missing-wedge artifacts outside it would not be penalized for them by any metric.

\textbf{RSM correlation} is the Pearson correlation, per voxel, between the ground-truth and predicted intensities across the $K$ RSM-locations, averaged over the mask. It measures the recovery of angular \emph{shape} independently of absolute scale, which is the physically meaningful quantity: orientation and anisotropy depend on the shape of the RSM, not on its normalization.

\textbf{Relative anisotropy (RA)} is the coefficient of variation of the intensity across the $K$ RSM-locations, $\mathrm{std}_k(I)/\mathrm{mean}_k(I)$: zero for an isotropic voxel and larger for strongly oriented ones. We report the mean absolute error of the RA with respect to the ground truth (RA MAE).

\textbf{Orientation error} is the angle between the predicted and ground-truth principal axes, obtained from the approximate symmetry axis estimate of \texttt{mumott}, averaged over the mask with weights proportional to the RA of the ground truth. The weighting matters: in a nearly isotropic voxel the principal axis is not defined and its estimate is noise.

\textbf{PSNR, SSIM} \citep{Wang2004} \textbf{and NRMSE} are computed on the $\ell=0$ channel only, the isotropic scattering volume, which is the closest analogue of a conventional tomogram. They capture spatial fidelity but are blind to angular structure, so they are read alongside the metrics above and not on their own. PSNR and NRMSE are computed from the masked voxels only; NRMSE is the root-mean-square error divided by the standard deviation of the ground-truth values. SSIM is a windowed metric that needs the local neighborhood of each voxel to be meaningful, so the full structural-similarity map is computed over the entire volume and only its masked entries are averaged, instead of restricting the volumes before running SSIM.

\textbf{Held-out and cross-mount NRMSE} require no ground truth. The reconstruction is passed through the forward operator onto projections that were excluded from the training and compared with the measurements; NRMSE is the root-mean-square error divided by the standard deviation of the measured values. In the cross-mount case these projections belong to a separate acquisition of the same sample at orientations that were geometrically inaccessible during training, and they are predicted in their own geometry.

\textbf{Orientation agreement (trabecular bone).} Two reconstructions $A$ and $B$ of the bone (from the \texttt{main} mount, the \texttt{remount} or the combined acquisition) are compared with the orientation error defined above, using $B$ as the reference: the mean angle between the principal orientations of $A$ and $B$, weighted by the RA of $B$. We report the average of the two directions ($A$ against $B$ and $B$ against $A$). For \methodname\ these values come from one run, not from the mean over four runs used in the tables.

\section{Isotropic-volume metrics on the phantoms}
\label{sec:si-iso}

Table~\ref{tab:gt-si} complements Table~1 of the main text with PSNR, SSIM and NRMSE of the isotropic ($\ell=0$) volume. \methodname\ has the best value of all three on every phantom. These metrics describe the spatial fidelity of the isotropic volume only and are blind to angular structure, which is why the main text reports orientation error and RSM correlation.

\begin{table}[H]
\centering
\caption{Isotropic ($\ell=0$) volume of the simulated phantoms. \methodname: mean $\pm$ standard deviation over four independent runs; the \mumottver\ baselines are deterministic. Best value per column in bold.}
\label{tab:gt-si}
\footnotesize
\input{tables/tab_gt_si.tex}
\end{table}

\section{No-network control}
\label{sec:app-control}

To test whether the improvement comes from the network or from the rest of the pipeline, the network is replaced by free per-voxel spherical-harmonic coefficients, trained with the same forward model, loss, optimizer and schedule. The learning rate of the coefficients is the base learning rate times a multiplier, which we vary over three values; Table~\ref{tab:control} reports the orientation error and RSM correlation for each. The best of the three multipliers is worse than \methodname\ on every phantom: orientation error $7.9^\circ$, $22.2^\circ$ and $40.7^\circ$ against \gtOrientNettM$^\circ$, \gtOrientNettT$^\circ$ and \gtOrientNettW$^\circ$ for \methodname\ (mean of four runs), and RSM correlation $0.791$, $0.949$ and $0.798$ against \gtCorrNettM, \gtCorrNettT\ and \gtCorrNettW. The network is therefore responsible for the improvement, and not the forward model, the loss, the optimizer or the schedule.

\begin{table}[H]
\centering
\small
\caption{No-network control: orientation error / RSM correlation of free per-voxel coefficients for three learning-rate multipliers (single runs), and of \methodname\ (mean of four runs) for comparison.}
\label{tab:control}
\begin{tabular}{@{}lcccc@{}}
\toprule
Dataset & $\times 3$ & $\times 10$ & $\times 30$ & \methodname \\
\midrule
nielsen-m & $11.2^\circ$ / 0.832 & $7.9^\circ$ / 0.791 & $19.2^\circ$ / 0.524 & $\gtOrientNettM^\circ$ / \gtCorrNettM \\
nielsen-t & $25.3^\circ$ / 0.931 & $22.2^\circ$ / 0.949 & $22.3^\circ$ / 0.951 & $\gtOrientNettT^\circ$ / \gtCorrNettT \\
nielsen-mammoth & $40.7^\circ$ / 0.798 & $41.0^\circ$ / 0.806 & $58.0^\circ$ / 0.519 & $\gtOrientNettW^\circ$ / \gtCorrNettW \\
\bottomrule
\end{tabular}
\end{table}

\section{Baselines with tuned regularization}
\label{sec:si-tuned}

The main text compares all methods without explicit regularization. A reader may object that regularizing the baselines would close the gap. We tested this on the three phantoms, where the ground truth makes it possible to tune the regularization and to judge the result with the quantities that matter, the orientation error, the RSM correlation and the relative-anisotropy error. We did not do it on the experimental datasets: there, no ground truth exists, the held-out NRMSE is only a proxy that measures how well the measurements are predicted and not how correct the orientations are (Section~\ref{sec:si-phantom-holdout}), and choosing the weight with it would mean tuning on the test set.

\paragraph{Procedure.} \SH\ and \GK\ of \mumottver\ were rerun with the Laplacian regularizer of \texttt{mumott} at the weights $w\in\{0,\,0.1,\,1,\,10,\,10^{2},\,10^{3},\,10^{4}\}$ and everything else as in the main text (same solver, band limit and iteration limits). For each phantom, method and metric we then took the weight for which that metric, evaluated against the ground truth, is best, so every cell of Table~\ref{tab:tuned} has its own weight, given next to the value. This is an oracle: a user without a ground truth cannot choose these weights, and picking the best of seven weights for each metric and phantom is the most favorable treatment that the baselines can receive. \ZH\ was not tuned. \methodname\ is unchanged: one configuration, no regularization and no tuning, mean and standard deviation over four runs as in Table~1 of the main text.

\begin{table}[H]
\centering
\caption{Phantoms: \SH\ and \GK\ with the Laplacian weight $w$ tuned against the ground truth (separately for each phantom and metric; the weight is given in parentheses) against \methodname\ with a single configuration and no regularization. Best value per phantom and metric in bold; \methodname\ is the best on every metric.}
\label{tab:tuned}
\footnotesize\setlength{\tabcolsep}{3pt}
\fittable{\input{tables/tab_tuned_baselines.tex}}
\end{table}

\paragraph{Result.} \methodname\ remains ahead on all three phantoms and all three metrics. Tuning improves the best orientation error of the baselines only modestly with respect to Table~1 of the main text, from $4.2^\circ$ to $4.1^\circ$ on \texttt{nielsen-m} (\GK), from $23.8^\circ$ to $23.7^\circ$ on \texttt{nielsen-t} (\SH) and from $24.8^\circ$ to $21.7^\circ$ on \texttt{nielsen-mammoth} (\GK), against $2.5^\circ$, $16.5^\circ$ and $8.8^\circ$ for \methodname. For the orientation error the best weight is often zero or small, and the weight that is best for one metric is not best for another, nor the same for the two baselines or the three phantoms (it ranges from $0$ to $10^{4}$). Even with an oracle choice, regularization of this kind therefore does not remove the advantage of the shared representation, and without the ground truth the weight would also have to be found for every sample.

\section{Held-out projections on the phantoms}
\label{sec:si-phantom-holdout}

The experimental datasets are scored on projections that were held out of the optimization, because no ground truth exists for them. On the phantoms both kinds of reference are available, so we can check what the held-out error says about the quality of a reconstruction. We repeat the reconstructions of the three phantoms with \SI{10}{\percent} of the projections (42 of 417, drawn at random with a fixed seed) held out, using the measured geometry (tilts up to \SI{45}{\degree}) and the same configurations as in the main text: \methodname\ with four independent runs, and \SH, \GK\ and \ZH\ of \mumottver\ with mumott's own projector and no regularization. Table~\ref{tab:phantom-holdout} gives the orientation error and the RSM correlation against the ground truth, and the NRMSE of the projections that were used in the optimization and of the held-out projections. To make the two NRMSE values comparable, the training NRMSE is evaluated on a random subset of the training projections of the same size as the held-out set.

\begin{table}[H]
\centering
\caption{Random holdout on the phantoms (\SI{10}{\percent} of the projections held out; the reconstructions use the remaining \SI{90}{\percent}). Orientation error and RSM correlation are measured against the ground truth. NRMSE is computed on 42 projections that were used in the optimization (random subset) and on the 42 that were held out; lower is better except for the RSM correlation. \methodname: mean $\pm$ standard deviation over four runs; baselines are single deterministic runs. Best value per phantom in bold.}
\label{tab:phantom-holdout}
\footnotesize\setlength{\tabcolsep}{3pt}
\fittable{\input{tables/tab_phantom_holdout.tex}}
\end{table}

Two observations follow. First, the held-out NRMSE selects \methodname\ as the best method on all three phantoms, in agreement with the ground-truth metrics, and the margin to the best baseline ranges from about \SI{4}{\percent} (\texttt{nielsen-t}) to about \SI{28}{\percent} (\texttt{nielsen-mammoth}). Second, it is not a faithful ranking of the baselines: on \texttt{nielsen-m} it puts \GK\ last although \GK\ has the lowest orientation error of the three, and on \texttt{nielsen-mammoth} it puts \SH\ ahead of \GK\ although the orientation errors are in the opposite order. It does identify the worst baseline on \texttt{nielsen-t} and \texttt{nielsen-mammoth}. The held-out error therefore measures how well the measurements are predicted, which is necessary for a correct reconstruction but not sufficient to order methods that predict them almost equally well.

The training projections show the effect that motivates held-out scoring. The unregularized \SH\ reconstruction has the lowest training NRMSE on \texttt{nielsen-m} and \texttt{nielsen-mammoth} ($0.023$ and $0.017$), but the highest orientation error among the baselines on the former and a large one on the latter, and its held-out NRMSE is about $2.0$ and $1.8$ times its training value. The error of \methodname\ rises by $10$ to \SI{15}{\percent} from training to held-out projections on all three phantoms. A voxel-wise parameterization can thus fit the measured data better while being less correct, and only the held-out projections show it. Note that the phantoms carry simulated shot noise, so all NRMSE values include a noise floor, and that this experiment tests the interpolation of projections within the measured range, not the extrapolation beyond it, which is the subject of the cross-mount and high-tilt tests of the main text.

\section{Robustness measured with the RSM correlation}
\label{sec:si-corr}

\begin{figure}[H]
\centering
\includegraphics[width=\textwidth]{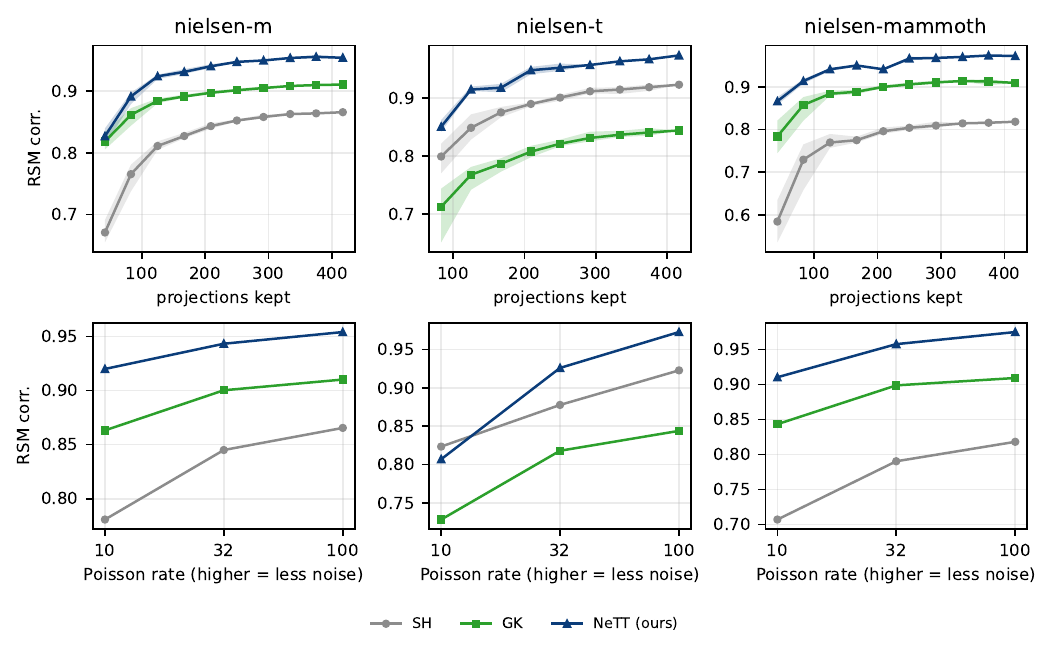}
\caption{RSM correlation (higher is better) against the number of projections retained (top) and against the shot-noise level (bottom), one column per phantom; protocol and notation as in the robustness figure of the main text.}
\label{fig:robustness-corr}
\end{figure}

Figure~\ref{fig:robustness-corr} repeats the robustness figure of the main text with the RSM correlation in place of the orientation error. The ordering of the methods is the same: \methodname\ keeps a higher correlation than both baselines at every number of projections on all three phantoms and at every noise level but one, the strongest noise (Poisson rate 10) on \texttt{nielsen-t}, where \SH\ is slightly higher.

\section{Sparse acquisition with Max-Min ordering}
\label{sec:app-maxmin}

\begin{figure}[H]
\centering
\includegraphics[width=\textwidth]{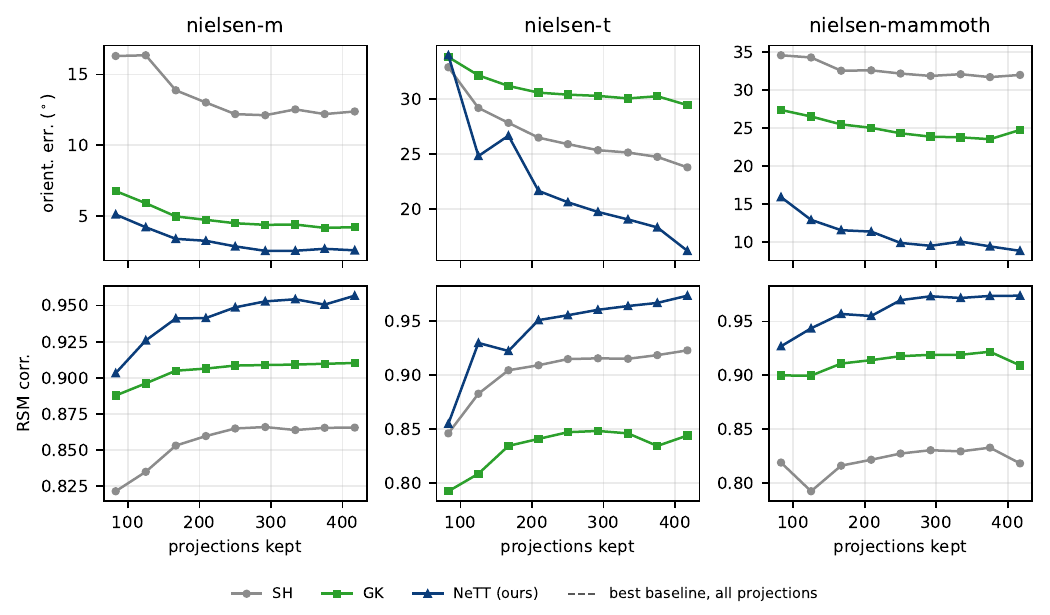}
\caption{Orientation error (top) and RSM correlation (bottom) against the number of projections retained, with the Max-Min removal order (a single order, no band).}
\label{fig:sparsity-maxmin}
\end{figure}

Figure~\ref{fig:sparsity-maxmin} repeats the sparse-acquisition experiment with a removal order that keeps the retained projections as evenly spread over the sphere of projection directions as possible (greedy farthest-point, Max-Min, as in the dynamic sampling of \citet{Wang2026}), one order per level and one run per method. The baselines are the same as in the main text. Because the retained projections are evenly spread, the baselines degrade less than under random removal, and the curves of all methods fall smoothly as projections are added. \methodname\ has a lower orientation error than both baselines at every level except the sparsest one (83 projections) on \texttt{nielsen-t}, where \SH\ is marginally better. On each phantom \methodname\ with a fraction of the projections is below the best baseline with all of them: with \SI{50}{\percent} of the projections on \texttt{nielsen-t}, with \SI{30}{\percent} on \texttt{nielsen-m} and with \SI{20}{\percent} on \texttt{nielsen-mammoth}.

\section{Cross-mount error inside and outside the reachable range}
\label{sec:si-split}

The cross-mount NRMSE of the main text pools all projections of the other mount. Table~\ref{tab:bone-split} separates them according to whether the training mount could have measured them. For a reconstruction from one mount, a projection of the other mount is \emph{inside} if its beam direction, in the sample frame, lies in the range of tilts that the goniometer of the training mount reaches (at most \SI{45}{\degree} from the plane orthogonal to its tilt axis, which is estimated from the beam directions of the mount, as for the missing arcs), and \emph{outside}, in the missing cone of the training mount, otherwise. The tilt axes of the two mounts are \SI{87.5}{\degree} apart, so that in both directions $137$ of the $224$ projections of the other mount are inside and $87$ outside. Inside projections are the analogue of the random holdout, because they lie between measured orientations, testing how well the algorithm interpolates, and outside projections are the analogue of the high-tilt holdout, because the orientations they probe are not constrained by the training data. The NRMSE of each subset is defined as in the main text, with the standard deviation of the subset in the denominator; pooling the two subsets recovers the cross-mount values of the main text (last row).

Inside the reachable range the four methods are close, and \methodname\ has the lowest error in both directions (0.159 and 0.162, against 0.162 and 0.168 for \ZH, the closest). Outside it, the error of \SH\ is about twice and that of \GK\ about $1.4$ times its value inside, whereas that of \methodname\ and \ZH\ rises by about \SI{25}{\percent} and \SI{16}{\percent}. \ZH\ is slightly lower than \methodname\ outside the reachable range: the two are tied from \texttt{main} to \texttt{remount} ($0.194$ against $0.198\pm0.009$), and \ZH\ is lower by about two standard deviations from \texttt{remount} to \texttt{main} ($0.190$ against $0.204\pm0.007$). The tie between \methodname\ and \ZH\ in the cross-mount column of Table~2 of the main text therefore combines a small advantage of \methodname\ inside the reachable range and a small disadvantage in the missing cone, whereas the advantage over \SH\ and \GK\ is largest in the missing cone. Leaving out the projections within \SI{5}{\degree} of the limit gives the same ordering (inside: \methodname\ 0.159, \ZH\ 0.163; outside: \methodname\ 0.207, \ZH\ 0.196, \SH\ 0.417, \GK\ 0.276; averages over both directions).

\begin{table}[H]
\centering
\caption{Cross-mount NRMSE of the trabecular bone, split by whether the projections of the test mount lie inside or outside the range of tilts reachable by the goniometer of the training mount (lower is better). \methodname: mean $\pm$ standard deviation over four independent runs; baselines deterministic. Lowest mean in bold. The last block averages both directions and reproduces the cross-mount column of the main text in its last row.}
\label{tab:bone-split}
\footnotesize\setlength{\tabcolsep}{3pt}
\fittable{\input{tables/tab_bone_split.tex}}
\end{table}

\section{Reading the experimental reconstructions}
\label{sec:si-reading}

\begin{figure}[H]
\centering
\includegraphics[width=\textwidth]{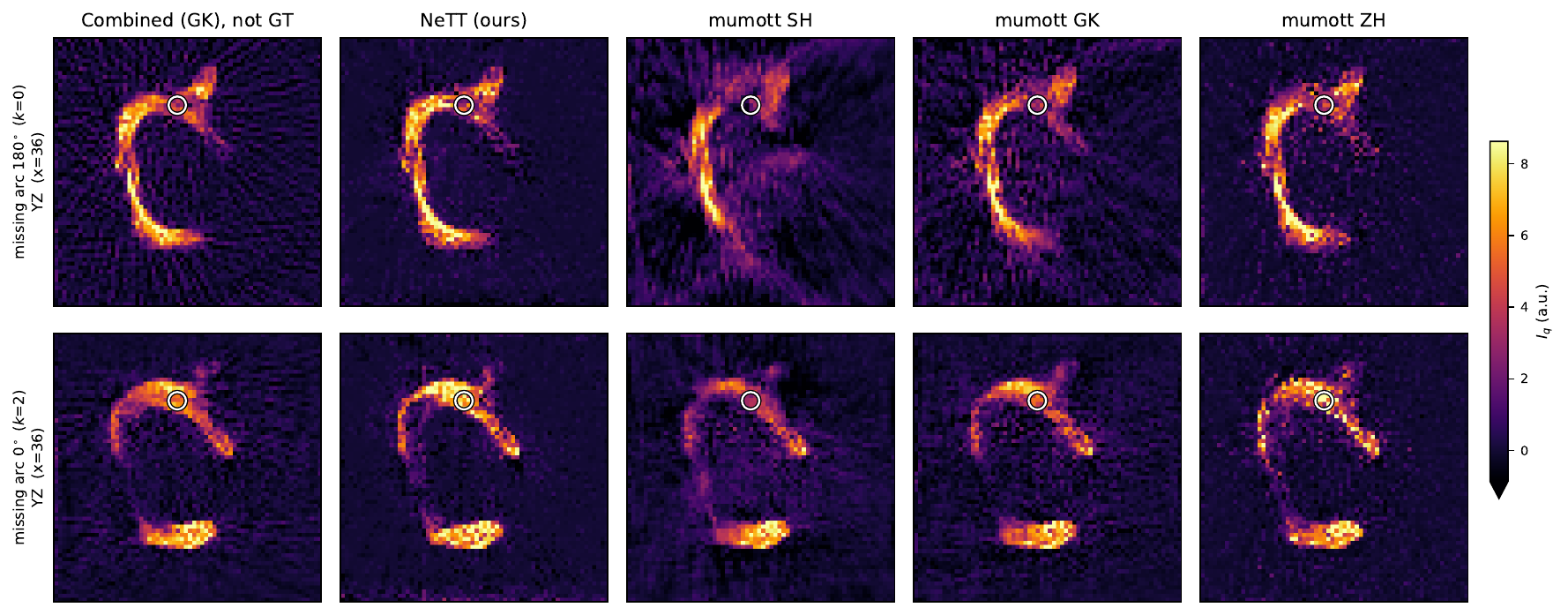}
\caption{Trabecular bone, same slice and same voxel (circle) at the worst-case RSM-location (top, missing arc \SI{180}{\degree}; as in the bone figure of the main text) and at a fully measured RSM-location (bottom, missing arc \SI{0}{\degree}), on one common color scale. First column: combined two-mount reconstruction (\GK; a visual anchor, not a ground truth). Then \methodname, \SH, \GK\ and \ZH\ from the \texttt{main} mount only. With complete angular coverage the methods largely agree, which isolates the missing wedge as the source of the differences in the top row.}
\label{fig:covered}
\end{figure}

The figures of the experimental data in the main text, and Fig.~\ref{fig:covered} here, use the format described in the Results: one RSM-location, the scalar volume it induces (a slice, or a projection for the steel wire), and below it the full RSM of the marked voxel as a pole figure, with a ring on the pole figure at the direction that the slice shows. No ground truth exists for these samples, so the reconstructions can only be compared with each other; for the bone, the combined two-mount reconstruction (first column, computed with \GK) is a visual anchor and not a truth, since it is produced by an algorithm.

\paragraph{Trabecular bone, worst-case RSM-location.} The marked RSM-location has a missing arc of \SI{180}{\degree}, so half of the angular range that constrains it is not measured. The anchor shows a curved strut with a side branch. \methodname\ recovers both with the least background. \SH\ is the most streaked, with intensity smeared far outside the strut. \GK\ keeps the strut but with a noisier background, and \ZH\ renders it as a granular, interrupted line. In the pole figure of the marked voxel, \methodname, \SH\ and \GK\ have the same arrangement of lobes as the anchor, whereas \ZH, which imposes a single symmetry axis, can only produce one straight band across the sphere.

\paragraph{Trabecular bone, fully measured RSM-location.} Figure~\ref{fig:covered} compares the slice of the worst-case RSM-location (top row, the first row of the bone figure of the main text) with the same slice at an RSM-location that the acquisition covers completely (bottom row, missing arc \SI{0}{\degree}), so that no missing wedge affects it. The methods are much closer together in the bottom row, as they should be: with complete angular information the reconstruction problem is well posed and the choice of algorithm matters far less. What remains are differences in the background (some streaking in \SH) and in the texture of the strut (speckle in \ZH). The large differences in the top row are therefore attributable to the missing wedge, and not to a general difference in fitting quality. The pole figures of the marked voxel are those of the main text and are not repeated.

\paragraph{Steel wire.} The scalar volume is shown as a projection, because the thin wire does not show in a slice. Its Bragg-peak intensity is organized in sharp, thread-like filaments along the wire. \methodname\ renders them with less smoothing and less background than \SH\ and \GK, and \ZH, which assumes the fiber symmetry that this sample has except where wires cross, gives a similar picture; \ZH\ is indeed the strongest baseline on this sample. \SH\ has noisy streaks around the wire, but its RSM keeps the bands, whereas \GK\ is smoother in space but oversmooths the angular structure, and the bands of its RSM are much weaker.

\paragraph{Beaver tooth.} The reconstructed volume contains a thin bright band that \methodname\ and \ZH\ recover; it is weaker and more diffuse in \SH, and \GK\ blurs it away. The RSM of the marked voxel shows what each basis set does to the angular structure: \methodname\ and \SH\ resolve a central lobe surrounded by concentric rings, \GK\ smooths the rings away, and \ZH, which imposes a single symmetry axis, can only produce parallel bands.

\paragraph{Aragonite and the \texttt{nielsen-t} phantom.} These are shown in Figs.~\ref{fig:nielsen-t} and~\ref{fig:aragonite} below in the same format.

\section{Additional qualitative results}
\label{sec:app-qual}

\begin{figure}[H]
\centering
\includegraphics[width=0.85\textwidth]{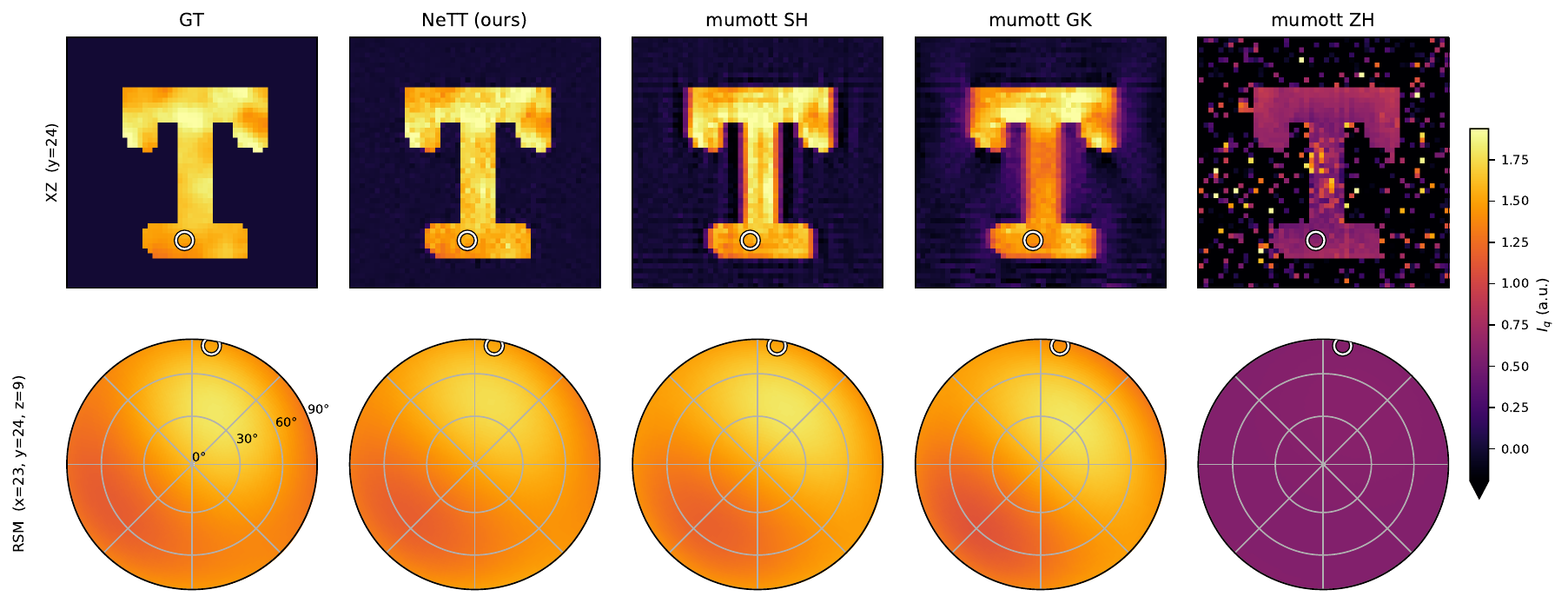}
\caption{\texttt{nielsen-t} along an RSM-location with a large missing wedge (missing arc \SI{179}{\degree}). Left to right: ground truth, \methodname, \SH, \GK, \ZH.}
\label{fig:nielsen-t}
\end{figure}

\begin{figure}[H]
\centering
\includegraphics[width=0.85\textwidth]{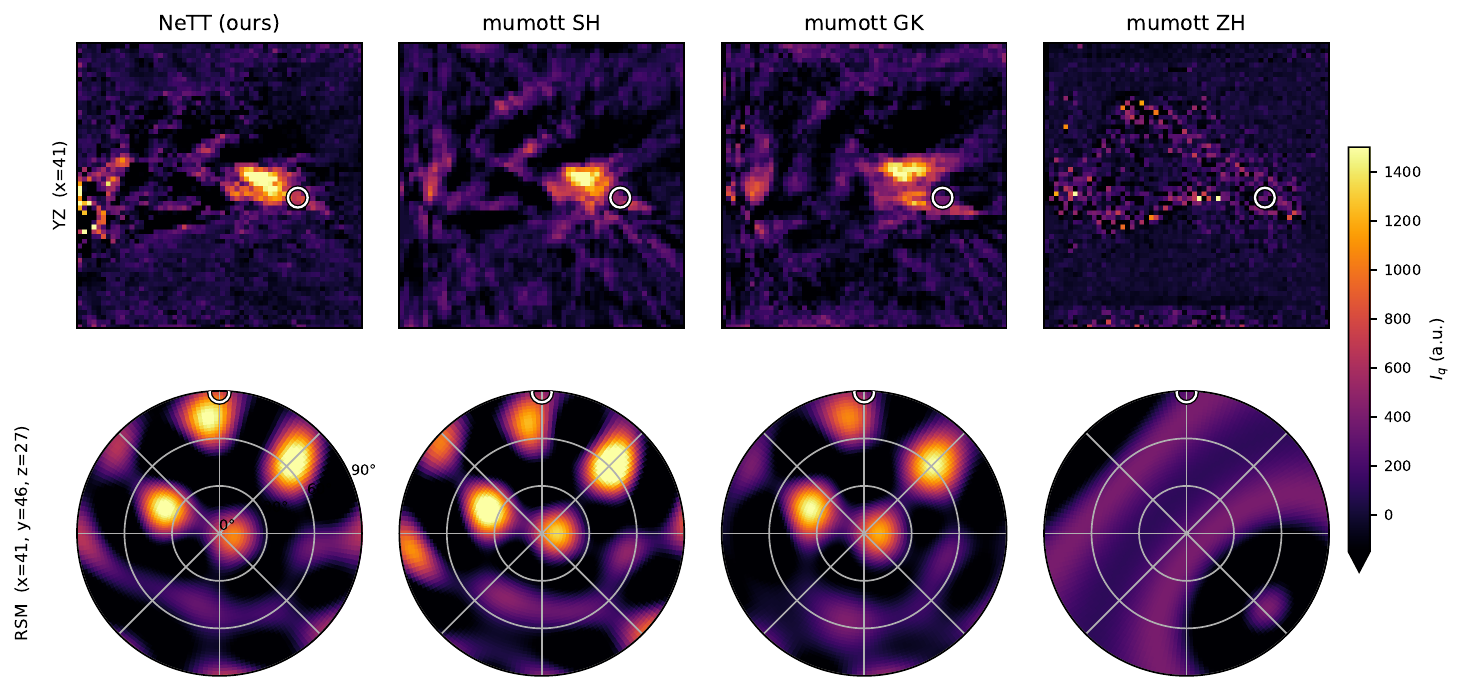}
\caption{Aragonite (WAXS, $q_{221}$ reflection). Left to right: \methodname, \SH, \GK, \ZH.}
\label{fig:aragonite}
\end{figure}

Figures~\ref{fig:nielsen-t} and~\ref{fig:aragonite} complete the qualitative figures of the main text, with the same conventions: an RSM-location with a large missing wedge (missing arc of at least \SI{160}{\degree}), central plane.

\end{document}

%% file: terms.tex
\usepackage{xspace}
\newcommand{\SWASTT}{SWASTT\xspace}

\newcommand{\methodname}{NeTT\xspace}

\newcommand{\mumottver}{mumott~2.3\xspace}
\newcommand{\SH}{SH\xspace}
\newcommand{\GK}{GK\xspace}
\newcommand{\ZH}{ZH\xspace}

\newcommand{\ellmax}{\ell_{\mathrm{max}}}
\newcommand{\qvec}{\hat{\boldsymbol{q}}}
\newcommand{\rvec}{\boldsymbol{r}}

\newsavebox{\fitbox}
\newcommand{\fittable}[1]{\sbox{\fitbox}{#1}\ifdim\wd\fitbox>\columnwidth\resizebox{\columnwidth}{!}{\usebox{\fitbox}}\else\usebox{\fitbox}\fi}

%% file: tables/numbers.tex
\newcommand{\gtOrientNettM}{2.5}

\newcommand{\gtOrientRatioM}{1.7}

\newcommand{\gtCorrNettM}{0.955}

\newcommand{\gtOrientNettT}{16.5}

\newcommand{\gtOrientZHT}{33.3}
\newcommand{\gtOrientRatioT}{1.4}

\newcommand{\gtCorrNettT}{0.972}

\newcommand{\gtCorrZHT}{0.318}

\newcommand{\gtOrientNettW}{8.8}

\newcommand{\gtOrientZHW}{41.0}
\newcommand{\gtOrientRatioW}{2.8}

\newcommand{\gtCorrNettW}{0.973}

\newcommand{\gtCorrZHW}{0.471}

\newcommand{\rlSteelRandGain}{6.0}

\newcommand{\rlSteelHighGain}{1.3}

\newcommand{\rlAragRandNett}{0.698}

\newcommand{\rlAragRandGain}{4.5}

\newcommand{\rlAragRandZH}{0.885}

\newcommand{\rlAragHighGain}{8.2}

\newcommand{\rlBeavRandNett}{0.471}

\newcommand{\rlBeavRandGain}{0.9}

\newcommand{\rlBeavRandZH}{0.800}

\newcommand{\rlBeavHighGain}{0.3}

\newcommand{\rlBoneCrossGainSH}{37}
\newcommand{\rlBoneCrossGainGK}{18}

\newcommand{\agrNettMR}{21.6}
\newcommand{\agrNettMC}{14.7}
\newcommand{\agrNettRC}{14.9}
\newcommand{\agrSHMR}{29.7}
\newcommand{\agrSHMC}{18.3}
\newcommand{\agrSHRC}{18.7}
\newcommand{\agrGKMR}{26.2}
\newcommand{\agrGKMC}{17.3}
\newcommand{\agrGKRC}{15.4}
\newcommand{\agrZHMR}{36.1}
\newcommand{\agrZHMC}{27.9}
\newcommand{\agrZHRC}{28.8}

\newcommand{\spCrossM}{125}

\newcommand{\spFactorM}{3.3}

\newcommand{\spCrossT}{209}

\newcommand{\spFactorT}{2.0}

\newcommand{\spCrossW}{42}

\newcommand{\spFactorW}{9.9}

%% file: tables/tab_gt_main.tex
\begin{tabular}{@{}llccc@{}}
\toprule
Dataset & Method & Orient.~err.$\downarrow$ & RSM corr.$\uparrow$ & RA MAE$\downarrow$ \\
\midrule
\multirow{4}{*}{nielsen-m} & \textbf{NeTT (ours)} & \textbf{2.5{\scriptsize$\pm$0.1}} & \textbf{0.955{\scriptsize$\pm$0.001}} & \textbf{0.028{\scriptsize$\pm$0.001}} \\
 & SH & 12.4 & 0.865 & 0.074 \\
 & GK & 4.2 & 0.910 & 0.040 \\
 & ZH & 7.6 & 0.882 & 0.061 \\
\midrule
\multirow{4}{*}{nielsen-t} & \textbf{NeTT (ours)} & \textbf{16.5{\scriptsize$\pm$0.3}} & \textbf{0.972{\scriptsize$\pm$0.000}} & \textbf{0.009{\scriptsize$\pm$0.000}} \\
 & SH & 23.8 & 0.923 & 0.018 \\
 & GK & 29.4 & 0.844 & 0.032 \\
 & ZH & 33.3 & 0.318 & 0.181 \\
\midrule
\multirow{4}{*}{nielsen-mammoth} & \textbf{NeTT (ours)} & \textbf{8.8{\scriptsize$\pm$0.4}} & \textbf{0.973{\scriptsize$\pm$0.003}} & \textbf{0.011{\scriptsize$\pm$0.001}} \\
 & SH & 32.0 & 0.818 & 0.021 \\
 & GK & 24.8 & 0.909 & 0.026 \\
 & ZH & 41.0 & 0.471 & 0.223 \\
\bottomrule
\end{tabular}

%% file: tables/tab_real.tex
\begin{tabular}{@{}llccc@{}}
\toprule
Dataset & Method & Random holdout & High-tilt holdout & Cross-mount \\
\midrule
\multirow{4}{*}{\shortstack[l]{steel wire\\(WAXS)}} & \textbf{NeTT (ours)} & \textbf{0.468{\scriptsize$\pm$0.003}} & \textbf{0.576{\scriptsize$\pm$0.005}} &  \\
 & SH & 0.581 & 0.724 &  \\
 & GK & 0.614 & 0.711 &  \\
 & ZH & 0.499 & 0.584 &  \\
\midrule
\multirow{4}{*}{\shortstack[l]{aragonite\\(WAXS)}} & \textbf{NeTT (ours)} & \textbf{0.698{\scriptsize$\pm$0.001}} & \textbf{0.909{\scriptsize$\pm$0.003}} &  \\
 & SH & 0.731 & 0.995 &  \\
 & GK & 0.743 & 0.999 &  \\
 & ZH & 0.885 & 0.990 &  \\
\midrule
\multirow{4}{*}{\shortstack[l]{beaver tooth\\(WAXS)}} & \textbf{NeTT (ours)} & \textbf{0.471{\scriptsize$\pm$0.000}} & \textbf{0.566{\scriptsize$\pm$0.001}} &  \\
 & SH & 0.475 & 0.568 &  \\
 & GK & 0.603 & 0.673 &  \\
 & ZH & 0.800 & 0.860 &  \\
\midrule
\multirow{4}{*}{\shortstack[l]{trabecular bone\\(SAXS)}} & \textbf{NeTT (ours)} &  &  & 0.177{\scriptsize$\pm$0.004} \\
 & SH &  &  & 0.280 \\
 & GK &  &  & 0.216 \\
 & ZH &  &  & \textbf{0.176} \\
\bottomrule
\end{tabular}

%% file: tables/tab_gt_si.tex
\begin{tabular}{@{}llccc@{}}
\toprule
Dataset & Method & PSNR$\uparrow$ & SSIM$\uparrow$ & NRMSE$\downarrow$ \\
\midrule
\multirow{4}{*}{nielsen-m} & \textbf{NeTT (ours)} & \textbf{14.7{\scriptsize$\pm$0.2}} & \textbf{0.961{\scriptsize$\pm$0.001}} & \textbf{1.71{\scriptsize$\pm$0.04}} \\
 & SH & -1.2 & 0.879 & 10.67 \\
 & GK & 5.4 & 0.940 & 4.99 \\
 & ZH & 9.1 & 0.949 & 3.26 \\
\midrule
\multirow{4}{*}{nielsen-t} & \textbf{NeTT (ours)} & \textbf{24.7{\scriptsize$\pm$0.1}} & \textbf{0.977{\scriptsize$\pm$0.001}} & \textbf{0.24{\scriptsize$\pm$0.00}} \\
 & SH & 13.1 & 0.937 & 0.91 \\
 & GK & 10.2 & 0.929 & 1.27 \\
 & ZH & -7.1 & 0.029 & 9.35 \\
\midrule
\multirow{4}{*}{nielsen-mammoth} & \textbf{NeTT (ours)} & \textbf{22.9{\scriptsize$\pm$0.2}} & \textbf{0.971{\scriptsize$\pm$0.002}} & \textbf{0.50{\scriptsize$\pm$0.01}} \\
 & SH & 8.3 & 0.897 & 2.67 \\
 & GK & 12.9 & 0.944 & 1.58 \\
 & ZH & 12.4 & 0.820 & 1.67 \\
\bottomrule
\end{tabular}

%% file: tables/tab_tuned_baselines.tex
\begin{tabular}{@{}llccc@{}}
\toprule
Phantom & Method & Orient.~err.~(\si{\degree}) & RSM corr. & RA MAE \\
\midrule
\multirow{3}{*}{nielsen-m} & \textbf{NeTT (ours)} & \textbf{2.5{\scriptsize$\pm$0.1}} & \textbf{0.955{\scriptsize$\pm$0.001}} & \textbf{0.028{\scriptsize$\pm$0.001}} \\
 & \SH\ (tuned) & 8.7{\scriptsize\ ($w{=}0$)} & 0.868{\scriptsize\ ($w{=}10$)} & 0.066{\scriptsize\ ($w{=}10^{4}$)} \\
 & \GK\ (tuned) & 4.1{\scriptsize\ ($w{=}0$)} & 0.916{\scriptsize\ ($w{=}1$)} & 0.041{\scriptsize\ ($w{=}1$)} \\
\midrule
\multirow{3}{*}{nielsen-t} & \textbf{NeTT (ours)} & \textbf{16.5{\scriptsize$\pm$0.3}} & \textbf{0.972{\scriptsize$\pm$0.000}} & \textbf{0.009{\scriptsize$\pm$0.000}} \\
 & \SH\ (tuned) & 23.7{\scriptsize\ ($w{=}1$)} & 0.924{\scriptsize\ ($w{=}0.1$)} & 0.018{\scriptsize\ ($w{=}0.1$)} \\
 & \GK\ (tuned) & 29.7{\scriptsize\ ($w{=}0.1$)} & 0.860{\scriptsize\ ($w{=}0$)} & 0.026{\scriptsize\ ($w{=}0$)} \\
\midrule
\multirow{3}{*}{nielsen-mammoth} & \textbf{NeTT (ours)} & \textbf{8.8{\scriptsize$\pm$0.4}} & \textbf{0.973{\scriptsize$\pm$0.003}} & \textbf{0.011{\scriptsize$\pm$0.001}} \\
 & \SH\ (tuned) & 31.2{\scriptsize\ ($w{=}100$)} & 0.841{\scriptsize\ ($w{=}1$)} & 0.020{\scriptsize\ ($w{=}10$)} \\
 & \GK\ (tuned) & 21.7{\scriptsize\ ($w{=}1$)} & 0.932{\scriptsize\ ($w{=}1$)} & 0.017{\scriptsize\ ($w{=}0$)} \\
\bottomrule
\end{tabular}

%% file: tables/tab_phantom_holdout.tex
\begin{tabular}{@{}llcccc@{}}
\toprule
Phantom & Method & Orientation error ($^\circ$) & RSM correlation & NRMSE, training projections & NRMSE, held-out projections \\
\midrule
\texttt{nielsen-m} & \methodname & \textbf{2.6{\scriptsize$\pm$0.1}} & \textbf{0.954{\scriptsize$\pm$0.001}} & 0.0316{\scriptsize$\pm$0.0002} & \textbf{0.0357{\scriptsize$\pm$0.0005}} \\
 & \SH & 12.2 & 0.865 & \textbf{0.0226} & 0.0456 \\
 & \GK & 4.4 & 0.910 & 0.0736 & 0.0835 \\
 & \ZH & 7.6 & 0.882 & 0.0449 & 0.0485 \\
\midrule
\texttt{nielsen-t} & \methodname & \textbf{18.1{\scriptsize$\pm$0.3}} & \textbf{0.967{\scriptsize$\pm$0.001}} & \textbf{0.0237{\scriptsize$\pm$0.0001}} & \textbf{0.0260{\scriptsize$\pm$0.0001}} \\
 & \SH & 24.6 & 0.918 & 0.0240 & 0.0271 \\
 & \GK & 29.6 & 0.846 & 0.0375 & 0.0366 \\
 & \ZH & 25.3 & 0.860 & 0.0268 & 0.0285 \\
\midrule
\texttt{nielsen-mammoth} & \methodname & \textbf{9.0{\scriptsize$\pm$0.5}} & \textbf{0.974{\scriptsize$\pm$0.002}} & 0.0190{\scriptsize$\pm$0.0003} & \textbf{0.0219{\scriptsize$\pm$0.0003}} \\
 & \SH & 31.7 & 0.822 & \textbf{0.0172} & 0.0306 \\
 & \GK & 23.7 & 0.918 & 0.0288 & 0.0353 \\
 & \ZH & 41.5 & 0.471 & 0.0761 & 0.0845 \\
\bottomrule
\end{tabular}

%% file: tables/tab_bone_split.tex
\begin{tabular}{@{}llrcccc@{}}
\toprule
Training $\to$ test mount & Test projections & $n$ & \methodname & \SH & \GK & \ZH \\
\midrule
\texttt{main} $\to$ \texttt{remount} & inside the reachable range & 137 & \textbf{0.159{\scriptsize$\pm$0.001}} & 0.181 & 0.186 & 0.162 \\
\texttt{main} $\to$ \texttt{remount} & outside (missing cone) & 87 & 0.198{\scriptsize$\pm$0.009} & 0.397 & 0.280 & \textbf{0.194} \\
\midrule
\texttt{remount} $\to$ \texttt{main} & inside the reachable range & 137 & \textbf{0.162{\scriptsize$\pm$0.001}} & 0.185 & 0.177 & 0.168 \\
\texttt{remount} $\to$ \texttt{main} & outside (missing cone) & 87 & 0.204{\scriptsize$\pm$0.007} & 0.378 & 0.245 & \textbf{0.190} \\
\midrule
average of both directions & inside the reachable range & & \textbf{0.161{\scriptsize$\pm$0.001}} & 0.183 & 0.182 & 0.165 \\
average of both directions & outside (missing cone) & & 0.201{\scriptsize$\pm$0.008} & 0.387 & 0.263 & \textbf{0.192} \\
average of both directions & all projections & & 0.177{\scriptsize$\pm$0.004} & 0.280 & 0.216 & \textbf{0.176} \\
\bottomrule
\end{tabular}